\documentclass[journal, twocolumn]{IEEEtran}

\usepackage[T1]{fontenc}
\usepackage{graphicx}
\ifCLASSOPTIONcompsoc
\usepackage[caption=false,font=normalsize,labelfont=sf,textfont=sf]{subfig}
\else
\usepackage[caption=false,font=footnotesize]{subfig}
\fi
\usepackage[cmex10]{amsmath}
\usepackage{amssymb,amsfonts,amsthm,bm}
\usepackage{algorithm,algorithmic}
\usepackage{array,booktabs,tabularx,makecell}
\usepackage{xcolor,colortbl,arydshln}
\usepackage{calc,enumitem,nicefrac,microtype,textcomp}
\usepackage{pythonhighlight,balance}
\usepackage{cite}
\usepackage{url}
\usepackage{hyperref}

\begin{document}

    \title{Large-Scale Combinatorial Optimizations Using Reinforcement Learning: GPU-based Massively Parallel Environments and Benchmark}
    \author{Ming Zhu\thanks{University of Chinese Academy of Sciences, Beijing, China. E-mail: \nolinkurl{zhumingpassional@gmail.com}.}}


    \maketitle

    \begin{abstract}
        Most large-scale combinatorial optimization (CO) problems are difficult to find high-quality solutions in the real-world. Reinforcement learning (RL) is a promising technique due to its powerful search capability; however, low sampling speed is a common bottleneck. Current benchmark works focus on instance-wise approaches and small-scale CO problems, while our work focuses on distribution-wise approaches on large-scale CO problems. To achieve this goal, we use GPU-based massively parallel environments to improve the sampling speed and obtain high-quality samples. In this paper, we build GPU-based massively parallel environments for large-scale CO problems (e.g., graph maxcut), i.e., each problem has two environments; and use them to train RL agents. We reproduce benchmark RL algorithms, targeting on distribution-wise approaches especially in large-scale CO problems, on both synthetic datasets and real-world datasets. Take the graph maxcut problem as an example. The sampling speed is improved by at least two orders over conventional implementations, and the scale (i.e., number of nodes) of trained problems is up to thousands of nodes, i.e., improved by one order. The objective value obtained by inference (100 $\sim$ 200 seconds) in the distribution-wise scenario is almost the same as the state-of-the-art (SOTA) solver Gurobi (running for 1 hour), and better than the SOTA RL-based approach. Although the used computing resource of our method (GPU) is more than Gurobi (CPU), we do not have to pay for the license every year; therefore, the total cost using our method may be lower than Gurobi. The code is available at: \url{https://github.com/Open-Finance-Lab/RLSolver}.
    \end{abstract}

    \begin{IEEEkeywords}
        Large-Scale Combinatorial Optimizations,  Reinforcement Learning, Massively Parallel Environments, Benchmark
    \end{IEEEkeywords}

    \section{Introduction}

    Large-scale combinatorial optimization (CO) problems are common in many realistic domains, such as financial portfolio allocation \cite{hautsch2019portfolio, zhou2019portfolio}, smart grids \cite{chakraborty2017scheduling, morstyn2022annealing}, and transportation \cite{agarwal2024Transport, delarue2020VrpRL}, which involve a large number of variables. It is difficult to obtain high-quality solutions for large-scale CO problems due to the exponential growth of the solution space with problem size. Conventional methods such as heuristics \cite{atkinson1994greedy, rehfeldt2023fasterMaxCutQUBO} and evolutionary algorithms \cite{cai2014evolutionary} often fail to find good solutions in a short time frame, and the performance mainly depends on human experiences and the fine-tuning of parameters. Deep reinforcement learning (RL) \cite{mazyavkina2021RLCO, bengio2021MLCO} offers a promising approach to solving large-scale CO problems for two advantages. First, RL possesses powerful search capabilities with the support of GPUs especially in large solution space. Second, RL can learn automatic heuristics \cite{dai2017S2V-DQN, chen2023mcpg, sun2023iSCO} from data without the need to hand-craft heuristics on a case-by-case basis.

    \begin{table}[tbh]
        \centering
        \caption{Sampling time ratio in ECO-DQN \cite{barrett2020ECO}.}
        \begin{tabular}{|c|c|c|c|}
            \hline
            Number of nodes & Sampling time (s) & Training time (s) & Ratio \\
            \hline
            40 & 103 & 195 & 52.5\% \\
            \hline
            60 & 297 & 481 & 61.7\% \\
            \hline
            80 & 308 & 522 & 59.1\% \\
            \hline
            100 & 678 & 1094 & 61.9\% \\
            \hline
        \end{tabular}
        \label{tab:samplingTimeRatio}
    \end{table}

    Low sampling speed is a bottleneck of RL algorithm for solving large-scale CO problems since a large number of samples are required for training \cite{makoviychuk2021isaac, sun2023iSCO}. As shown in Tab.~\ref{tab:samplingTimeRatio} in the ECO-DQN \cite{barrett2020ECO} method, the sample time is at least one half of the training time if using CPUs for sampling and GPUs for training. Training the policy network is essentially estimating the gradients via a Markov chain Monte Carlo (MCMC) simulation, which requires a large number of samples from environments especially for large-scale CO problems. Moreover, the solution space in CO problems increases exponentially with the problem size, making the sampling speed more important. Existing CPU-based environments have two significant disadvantages: 1) The number of CPU cores is typically small, generally ranging from 16 to 128, resulting in a small number of parallel environments. 2) The communication link between CPUs and GPUs has limited bandwidth. The samples obtained on CPUs are sent to GPUs for training a policy network, and then the new policy will be returned to CPUs, which is inefficient.

    Researchers propose to use GPU-based parallel environments in RL methods \cite{gulino2024waymax, lechner2024gigastep_MARL, rutherford2024jax_MARL, bonnet2023jumanji_RL, berto2023RL4CO, nair2015parallel, clemente2017efficient} for CO problems. Our work has several differences from the current works. Table~\ref{tab:compareLibs} show the comparison of libraries: or-gym \cite{hubbs2020OrGym}, Jumanji \cite{bonnet2023jumanji_RL}, RL4CO \cite{berto2023RL4CO}, and our RLSolver. First, current works such as or-gym, Jumanji and RL4CO  only support the graphs denoted by the Cartesian coordinates and cannot learn non-Euclidean topology, which is very important and commonly seen in the real-world. Our work targets on distribution-wise approaches, which supports arbitrary distributions. Second, the current works do not cover comprehensive RL methods in this community. Jumanji only provides A2C \cite{mnih2016A2C} methods. RL4CO only provide three methods: A2C \cite{mnih2016A2C}, PPO \cite{schulman2017PPO}, and reinforce \cite{zhang2021sample_REINFORCE}. All the above methods except reinforce are actor-critic (AC) algorithms \cite{cheng2022AC_RL}. Third, this community crosses two domains: operations research (OR) and RL, and RLSolver supports the methods using the state-of-the-art (SOTA) commercial solver (i.e., Gurobi) based OR methods and the integration of RL and OR (i.e., RL + OR in the last column of Tab.~\ref{tab:compareLibs}). Gurobi based ILP or QUBO/Ising models have been implemented. Column generation (CG) \cite{chabrier2006VRP_CG} is another OR method, and is effective for the CO problems where the number of variables is much more than constraints, such as vehicle routing problem (VRP). Some works use RL to learn OR methods such as branching \cite{zhang2022branch}, cutting plane \cite{tang2020learn_to_cut}, or CG \cite{yuan2024RLCG}. However, Jumanji and RL4CO do not support them.

    \begin{table*}[tbh]
        \small
        \centering
        \caption{Comparison of libraries in RL for CO problems.}
        \begin{tabularx}{\textwidth}
        {
            |p{\dimexpr.079\linewidth-2\tabcolsep-1.3333\arrayrulewidth}
            |p{\dimexpr.1350\linewidth-2\tabcolsep-1.3333\arrayrulewidth}
            |p{\dimexpr.080\linewidth-2\tabcolsep-1.3333\arrayrulewidth}
            |p{\dimexpr.045\linewidth-2\tabcolsep-1.3333\arrayrulewidth}
            |p{\dimexpr.090\linewidth-2\tabcolsep-1.3333\arrayrulewidth}
            |p{\dimexpr.090\linewidth-2\tabcolsep-1.3333\arrayrulewidth}
            |p{\dimexpr.1236\linewidth-2\tabcolsep-1.3333\arrayrulewidth}
            |p{\dimexpr.0936\linewidth-2\tabcolsep-1.3333\arrayrulewidth}
            |p{\dimexpr.0886\linewidth-2\tabcolsep-1.3333\arrayrulewidth}
            |p{\dimexpr.1067\linewidth-2\tabcolsep-1.3333\arrayrulewidth}
            |p{\dimexpr.0736\linewidth-2\tabcolsep-1.3333\arrayrulewidth}
            |
        }
            \hline
            Library & RL methods & Supported   & AC & Non-AC  &  Euclidean  &Non-Euclidean  & Distribution & Instance&  Commercial  & RL+OR\\
            &  &  pattern & algs &  algs &   topology & topology & -wise & -wise &  OR solver &  \\
            \hline
            or-gym  & PPO    &  I     & Y     & N& Y &N &Y &N &N  &  N \\
            \hline
            Jumanji   & A2C    &  I,  II     & Y     & N& Y &N &Y &N &N  &  N \\
            \hline
            RL4CO    & A2C, PPO,     &  I     & Y      & Only   &   Y &N &Y &N &N  &  N \\
            &  reinforce &     &       & reinforce  &  & & & &  &  \\
            \hline
            RLSolver & S2V-DQN, ECO-DQN,  MCPG, PPO,  PI-GNN,   &  I,  II    & Y      & Y & Y &Y &Y &Y &Y &  Y  \\
            (Ours) & dREINFORCE, iSCO, etc &     &       &  &  & & & & &   \\
            \hline
        \end{tabularx}
        \label{tab:compareLibs}
    \end{table*}

    To address the bottleneck of low sampling speed, we use GPU-based massively parallel environments that have several advantages. 1) There are several thousands of cores on a GPU that can be used to build massively parallel environments. Our implementations allow up to $32,768$ parallel environments. 2) The communication between CPUs and GPUs is bypassed, since the samples are stored as GPU tensors and thus readily available for training policy networks. 3) The RL-based methods using GPU-based parallel environments in two important patterns of this community are implemented, which cover most of existing RL methods. Users can implement their RL methods using parallel environments easily following the common instructions. 4) With the help of GPU-based parallel environments, RL-based distribution-wise approaches can train policy networks on large-scale CO problems.

    Our contributions are summarized as follows:
    \begin{itemize}
        \item We build GPU-based massively parallel environments for several common large-scale CO problems, and each problem has two environments, inspired by Isaac gym \cite{makoviychuk2021isaac} (i.e., physical simulations for robot learning). Our implementations allow up to $32,768$ parallel environments. The communication bottleneck between CPUs and GPUs is bypassed.

        \item We reproduce benchmark RL algorithms using GPU-based massively parallel environments, targeting on distribution-wise approaches, on both synthetic datasets and real-world datasets. These approaches cover most important patterns in this community. We will add new RL algorithms if they spring in the future which fall in these patterns. The results demonstrate a significant speedup in both training efficiency and sampling speed.

        \item By utilizing GPU-based massively parallel environments, RL-based distribution-wise approaches can be trained on large-scale CO problems, e.g., thousands of nodes compared with hundreds of nodes \cite{dai2017S2V-DQN, fu2021Att-GCN, drori2020RLCO_distri} in current works. That is, the scale is improved by one order.

        \item In a distribution-wise approach supported by massively parallel environments, the objective value by inference (100 $\sim$ 200 seconds) is almost the same as the SOTA solver Gurobi (running for 1 hour) and better than the current SOTA distribution-wise RL-based approach.
    \end{itemize}

    The remainder of this paper is organized as follows.
    Section \ref{sec:CO} describes two formulations of CO problems.
    Section \ref{sec:existing} describes existing RL methods for CO problems. In Section \ref{sec:env}, we develop massively parallel environments for RL algorithms. Section \ref{sec:performance} demonstrates the performance. Section \ref{sec:Conclusion} concludes this work.

    \section{Combinatorial Optimization Problems}\label{sec:CO}

    Combinatorial optimization (CO) problems aim to find a high-quality solution from a large search space, where the number of feasible solutions grows exponentially with the size of the problem. There are two common formulations for CO problems: integer linear programming (ILP) model and quadratic unconstrained binary programming (QUBO) model (a.k.a., Ising model formulation).

    \subsection{ILP Formulation}

    \label{sec:ILP_approach}

    Integer linear programming (ILP) is a standard formulation  \cite{ibaraki1976integer} with the \textit{canonical form}:
    \begin{equation}\label{IP_formulation}
    \begin{split}
        \min &~ \bm{c}^T \bm{x} \\
        \text{s.t.}~&\bm{A} \bm{x} \leq \bm{b},~~~\bm{x} \geq 0, ~~~~\bm{x} \in \mathbb{Z}^n,
    \end{split}
    \end{equation}
    where $\bm{x}$ is a vector of $n$ decision variables, $\bm{c}$ is a vector of $n$ coefficients, $\bm{A} \in \mathbb{R}^{m \times n}$ and $\bm{b} \in \mathbb{R}^m$ together denote $m$ linear constraints, and $\bm{x} \in \mathbb{Z}^n$ implies that we are interested in integer solutions.

    \subsection{QUBO Formulation} \label{sussec:QUBO}

    Consider a 1D Ising model \cite{cipra1987introduction, rehfeldt2023fasterMaxCutQUBO} with a ring structure and an external magnetic field $h_i$, there are $N$ nodes with $(N + 1) = 1 ~\text{mod}~ N$; a node $i$ has a spin $\bm{x}_i \in \{ +1, -1 \}$ (where $+1$ for up and $-1$ for down). Two adjacent sites $i$ and $i + 1$ have an energy $w(i, i + 1)$ or $-w(i, i + 1)$ if they have the same direction or different directions, respectively.

    The whole system will evolve into the ground state with the minimum Hamiltonian:
    \begin{equation}\label{ising_hamiltonian}
    \min~ f(\bm{x}) = - \sum^N_{i = 1} h_i \bm{x}_i ~~ - \alpha~~ \sum^N_{i = 1} w(i, i+1) \bm{x}_i \bm{x}_{i+1} ,
    \end{equation}
    where $\alpha > 0$ is a weight, the first term is defined on nodes, and the second term is defined on nodes' interactions.


    \section{Existing Methods for CO Problems} \label{sec:existing}


    Combinatorial optimization (CO) problems aim to find a high-quality solution from a large discrete search space, where the number of feasible solutions grows exponentially with the problem size. There are two common formulations for CO problems: integer linear programming (ILP) model and quadratic unconstrained binary programming (QUBO) model (a.k.a., Ising model formulation).

    \subsection{Classical Methods}

    To solve CO problems, researchers may first formulate them as integer linear programming (ILP). Then ILP is relaxed to linear programming (LP), i.e., change integer variables to continuous ones. And then LP solutions are obtained by using the simplex method \cite{nash2000simplex}. However, the LP solutions may not be all integers; and therefore, the following two methods are used to obtain integer solutions.


    \textbf{Branch-and-bound} method \cite{brusco2005branch} iteratively selects a non-integer variable to branch, i.e., dividing the original problem into two smaller subproblems, and then chooses a branch that may result in a good solution. This process iterates until a good integer solution is obtained. 



    \textbf{Cutting plane} method \cite{marchand2002cutting} adds a series of cutting planes (linear constraints) so that the feasible region of the relaxation problem is reduced, but all the feasible integer solutions are retained. Finally, the original constraints and the added cutting planes constitute a minimum convex hull so that we obtain the optimal integer solution by directly solving the new LP using the simplex method \cite{nash2000simplex}.

    \subsection{Heuristic Methods}


    \textbf{Greedy algorithm} starts from empty set $S = \emptyset$ and will construct a solution by sequentially adding nodes to a partial solution $S$, based on maximizing some evaluation function $Q(\cdot)$ that measures the quality of a node in the context of the current partial solution.

    \textbf{Local search} starts with an initial solution and searches a better neighborhood solution. It improves the current solution iteratively: it replaces the current solution and the search continues if such a solution is found, and returns a locally optimal solution otherwise.




    \textbf{Simulated annealing} \cite{dowsland2012simulated} is a metaheuristic to approximate global optimization. It is based on the analog of metal's cool and anneal. It selects a better/worse neighboring state with a high/low acceptance probability over many neighboring states according to the current temperature. This prevents being stuck in local optima. The temperature decreases and finally converges over iterations, i.e., reaching a solid state with minimum energy.

    \section{Combinatorial Optimization Problems}\label{sec:CO}

    Combinatorial optimization (CO) problems aim to find a high-quality solution from a large search space, where the number of feasible solutions grows exponentially with the size of the problem. There are two common formulations for CO problems: integer linear programming (ILP) model and quadratic unconstrained binary programming (QUBO) model (a.k.a., Ising model formulation).

    \subsection{ILP Formulation}

    \label{sec:ILP_approach}

    Integer linear programming (ILP) is a standard formulation  \cite{ibaraki1976integer} with the \textit{canonical form}:
    \begin{equation}\label{IP_formulation}
    \begin{split}
        \min &~ \bm{c}^T \bm{x} \\
        \text{s.t.}~&\bm{A} \bm{x} \leq \bm{b},~~~\bm{x} \geq 0, ~~~~\bm{x} \in \mathbb{Z}^n,
    \end{split}
    \end{equation}
    where $\bm{x}$ is a vector of $n$ decision variables, $\bm{c}$ is a vector of $n$ coefficients, $\bm{A} \in \mathbb{R}^{m \times n}$ and $\bm{b} \in \mathbb{R}^m$ together denote $m$ linear constraints, and $\bm{x} \in \mathbb{Z}^n$ implies that we are interested in integer solutions.

    \subsection{QUBO Formulation} \label{sussec:QUBO}

    Consider a 1D Ising model \cite{cipra1987introduction, rehfeldt2023fasterMaxCutQUBO} with a ring structure and an external magnetic field $h_i$, there are $N$ nodes with $(N + 1) = 1 ~\text{mod}~ N$; a node $i$ has a spin $\bm{x}_i \in \{ +1, -1 \}$ (where $+1$ for up and $-1$ for down). Two adjacent sites $i$ and $i + 1$ have an energy $w(i, i + 1)$ or $-w(i, i + 1)$ if they have the same direction or different directions, respectively.

    The whole system will evolve into the ground state with the minimum Hamiltonian:
    \begin{equation}\label{ising_hamiltonian}
    \min~ f(\bm{x}) = - \sum^N_{i = 1} h_i \bm{x}_i ~~ - \alpha~~ \sum^N_{i = 1} w(i, i+1) \bm{x}_i \bm{x}_{i+1} ,
    \end{equation}
    where $\alpha > 0$ is a weight, the first term is defined on nodes, and the second term is defined on nodes' interactions.

    \section{RL Methods for CO Problems} \label{sec:existing}

    Reinforcement learning (RL) learns a policy (approximated by neural networks) through the interactions with the environments, without using human labels, which attracts attentions from the CO community. Many researchers propose to build environments \cite{prouvost2021ecole, lechner2024gigastep_MARL, rutherford2024jax_MARL, bonnet2023jumanji_RL} for RL-based methods. Ecole \cite{prouvost2021ecole} is a library for learning especially RL inside mixed integer linear programming (MILP)  solvers, which works in cooperation with the MILP solver SCIP \footnote{SCIP: \url{https://www.scipopt.org/}} that acts as a controllable algorithm.

    GPU-based massively parallel environments attract attention in the RL domain. Gigastep \cite{lechner2024gigastep_MARL} and JaxMARL \cite{rutherford2024jax_MARL} are two typical multi-agent RL (MARL) libraries with parallel environments. Gigastep and JaxMARL only provide MARL algorithms without using them for CO problems. The RL4CO library \cite{berto2023RL4CO} provides a unified framework for RL-based CO algorithms in PyTorch \cite{paszke2019pytorch}. Jumanji \cite{bonnet2023jumanji_RL} presents a diverse suite of scalable reinforcement learning environments in JAX. Pgx \cite{koyamada2023pgxGame} and Craftax \cite{matthews2024craftaxGame} focus on parallel simulators for games. All the above research works show the significance of GPU-based parallel environments in RL.

    Current RL-based methods for CO problems are classified to two categories: instance-wise and distribution-wise scenarios. In the instance-wise scenario, also named as end-to-end, RL-based methods solve the problem case by case. In the distribution-wise scenario, RL-based methods train neural networks based on samples, and then obtain the solution by inference. Both scenarios require a large number of samples, especially the distribution-wise scenario since it requires the samples over all the distribution.

    \textbf{Existing works do not cover most RL patterns.} Jumanji provides only one RL algorithm, i.e., A2C \cite{mnih2016A2C}.  RL4CO \cite{berto2023RL4CO} provides REINFORCE \cite{zhang2021sample_REINFORCE}. Moreover, Jumanji \cite{bonnet2023jumanji_RL} and RL4CO \cite{berto2023RL4CO} can only learn the graphs with Euclidean topology. RL-based annealing algorithms \cite{chen2023mcpg, liu2024quantum, li2021RLCO, lu2023ROCO} are important typical methods, which fall in a dense-rewards pattern described in Section \ref{sec:env}, while the above works do not cover them. We provide the RL methods covering most patterns.

    \textbf{Existing works can not train neural networks on large-scale problems.} The scale of trained problems in current research works is generally small, e.g., 20$\sim$50 \cite{fu2021Att-GCN} or 100 \cite{drori2020RLCO_distri} nodes in TSP, 50$\sim$100 nodes in the graph maxcut problem \cite{dai2017S2V-DQN}. With the support of GPU-based massively parallel environments, the performance of current RL-based methods, especially the trained problem size in the distribution-wise scenario, can be significantly improved. Different from the above benchmark works, we use GPU-based parallel environments in RL to train large-scale CO problems with thousands of nodes.

    \section{Massively Parallel CO Environments on GPUs} \label{sec:env}

    For RL algorithms, the sampling is based on Monte Carlo Markov chain (MCMC) simulations. We build massively parallel environments on GPUs. In particular, we propose gym-style templates of building parallel environments: all components such as parallel solutions and objective values are stored as GPU tensors, thus all operations are executed parallelly on GPUs.

    \textbf{Example}. Take the graph maxcut problem \cite{rehfeldt2023fasterMaxCutQUBO} as an example. The problem definition is as follows: divide the nodes on a graph into two subsets so that the sum of weights between two subsets is maximized.

    We assume the graph has $M$ nodes, and we build $N$ environments on one GPU. To enable parallel operations, we use a tensor of size $N \times M$ to store all the solutions for these parallel environments. All the operations are executed parallelly using PyTorch \cite{paszke2019pytorch}, and if we use $L$ GPUs, it will support $N \times L$ environments.

    \begin{figure*}[htb]
        \centering
        \includegraphics[scale=0.39]{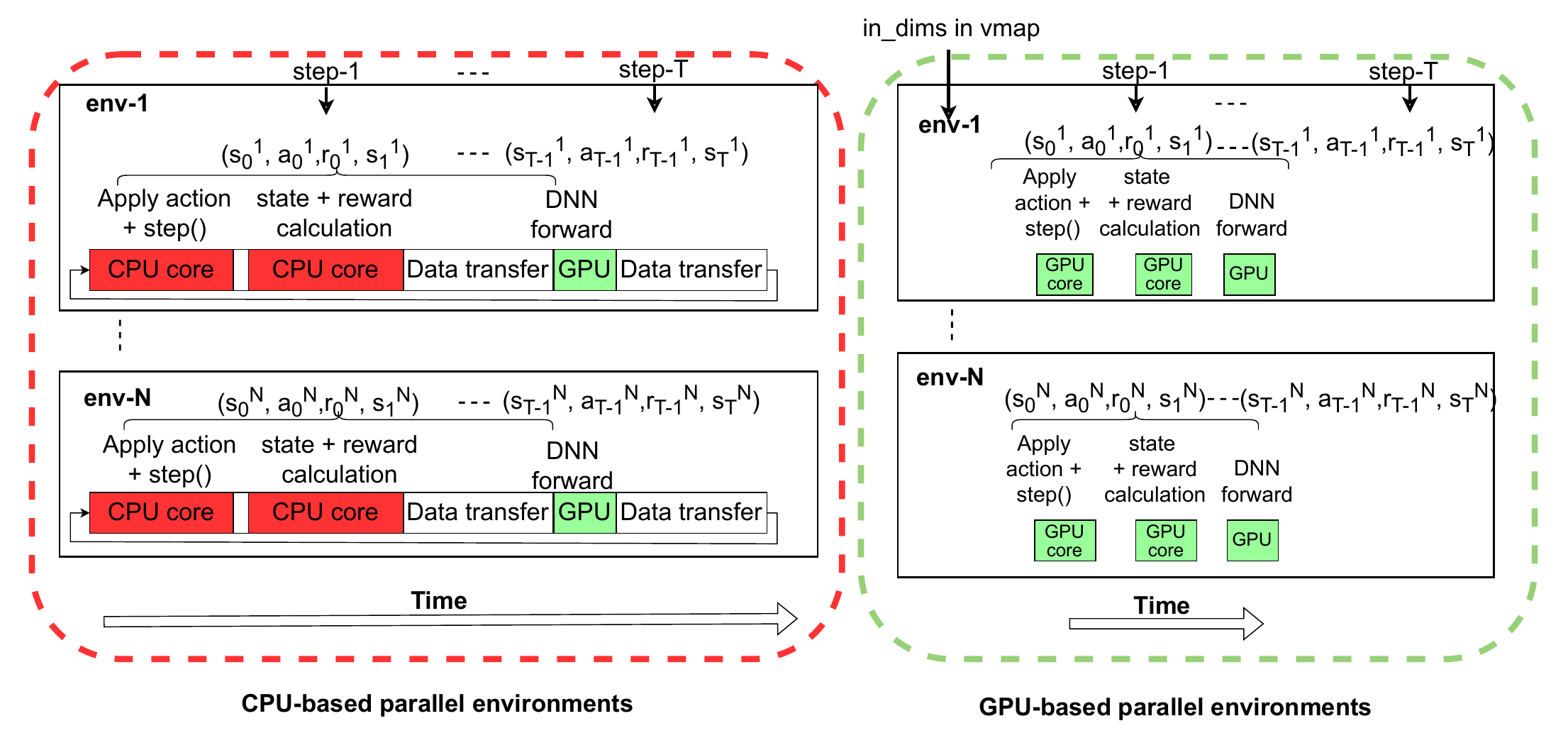}
        \caption{CPU and GPU based massively parallel environments in sparse-rewards Pattern (I). $N$ is the number of parallel environments, and $T$ is the number of steps in one trajectory. }
        \label{fig:parallelSimGpuCpu}
    \end{figure*}

    \textbf{CPU vs. GPU}. Fig.~\ref{fig:parallelSimGpuCpu} shows CPU and GPU based massively parallel environments in sparse-rewards Pattern (I) discussed in this section. In CPU based massively parallel environments, the step function, state and reward calculation are executed on CPUs, and then they are transferred to GPUs for deep neural work (DNN) forward, and finally they are transferred to CPUs. While in GPU based massively parallel environments, all operations are executed on GPUs. The data transfer between CPUs and GPUs is bypassed. Therefore, it is much faster on GPUs than CPUs. In GPU based massively parallel environments, we utilize the vmap function of PyTorch \cite{paszke2019pytorch}, which can map operations over some dimension (i.e., $N$) onto parallel GPU cores, exploiting the parallelism of operations. In multiple-GPU scenario, we use pmap of PyTorch \cite{paszke2019pytorch}. Therefore, we construct GPU-based massively parallel environments and provide operations via vmap. The $step$ function has the current state and action as inputs, and the reward and the next state as outputs. The use of vmap for the $step$ function is as follows:
    \begin{eqnarray}
        && step\_vmap = vmap(step, in\_dims = 0, out\_dims = 0), \nonumber
    \end{eqnarray}
    where $in\_dims$ is the dimension of the parallel environments, and $out\_dims$ is the output dimension.

    \textbf{Speedup}. The speedup using massively parallel environments following Amdahl's law \cite{amdahl2013AmdahlLaw} is calculated by
    \begin{equation}
        \text{speedup} = \frac{1}{1 - \alpha + \frac{\alpha}{N’}},
    \end{equation}
    where $\alpha$ is the occupied time ratio of sampling, and $N’$ is the speedup of sampling using massively parallel environments. $N’$ is positively correlated with the number of environments $N$. The more parallel environments, the higher speedup.

    We introduce two typical patterns for massively parallel MCMC simulations:
    \begin{itemize}
        \item \textbf{Sparse-rewards Pattern (I)}: RL-based heuristic \cite{dai2017S2V-DQN, sun2023iSCO} formulates the CO problem as Markov decision process (MDP), and then use RL algorithms to select the node with the maximum Q-value and add it into the solution set.
        \item \textbf{Dense-rewards Pattern (II)}: policy-based methods \cite{liu2023k_spin_Ising, mohseni2022Ising, liu2024quantum} first formulate the CO problem by the Ising or quadratic unconstrained binary programming (QUBO) model, and then learn a policy using RL algorithms (e.g., REINFORCE \cite{zhang2021sample_REINFORCE}) to minimize the Hamiltonian \cite{liu2023k_spin_Ising, liu2024quantum} objective function. 
    \end{itemize}

    \begin{table*}[htb]
        \centering
        \caption{Existing RL algorithms follow two patterns.}
        \begin{tabular}{|c|c|c|}
            \hline
            & \textbf{Sparse-rewards Pattern (I)} & \textbf{Dense-rewards Pattern (II)} \\
            \hline
            Space & MDP: ($\mathcal{S}, \mathcal{A}, \mathcal{R}, \mathcal{P}, \gamma$)& ($\mathcal{S}, f$)  \\
            \hline
            Deterministic &  No  & Yes \\
            \hline
            Initial distribution &  $d(s_0)$ & $d(s_0)$ \\
            \hline
            Reward & $ r(s, a) = f(s \bigcup \{ a \}) - f(s)$ & $r(s, s') = f(s')$ \\
            \hline
            Policy & $\pi(a|s): \mathcal{S} \longrightarrow \mathcal{A} $ & $\pi(s'|s): \mathcal{S} \longrightarrow \mathcal{S} $ \\
            \hline
            Transition & $\mathcal{S} \times \mathcal{A} \longrightarrow \mathcal{S}$  & $\mathcal{S} \longrightarrow \mathcal{S}$\\
            \hline
            Trajectory & $\tau = (s_0, a_0, r_1, \ldots, s_T, a_T, r_{T + 1})$ & $\tau = (s_0, s_1, \ldots, s_T)$\\
            \hline
            Trajectory probability & $P(\tau) = d(s_0) \Pi^T_{t = 1} [\pi (a_{t - 1} | s_{t - 1}) $ & $P(\tau) = d(s_0) \Pi^T_{t = 1} \pi (s_t | s_{t - 1})$ \\
            & $ ~~~~~\times P(s_t| s_{t - 1}, a_{t - 1})]$ &  \\
            \hline
        \end{tabular}
        \label{tab:two_patterns}
    \end{table*}

    Table~\ref{tab:two_patterns} compared the above two patterns in detail. $\gamma$ is the discount factor, and $\theta$ is the parameters of neural networks, and $f$ is the objective function of CO problems.

    The two patterns have several differences. First, their application scopes are different. The application scope of sparse-rewards Pattern (I) may be smaller than dense-rewards Pattern (II) since it may not handle the problems which can not be modeled by adding node one by one, e.g., the portfolio optimization problem. dense-rewards Pattern (II) has wider application scope since most CO problems can be formulated by QUBO. Second, the functionalities of the neural works are different. In sparse-rewards Pattern (I), the neural works are used for approximating the policy and Q-value. While in dense-rewards Pattern (II), the neural works are only used for approximating the policy.

    \subsection{Sparse-rewards Pattern (I) for CO Environments}

    The objective function and gradient are
    \begin{eqnarray}
        && \hspace{-0.2in} J_I(\theta) = \mathbb{E} \left[ \sum^N_{n = 1} \sum^T_{t = 1} r(s^n_t, a^n_t) + \gamma Q'(s^n_{t + 1}, \pi(s^n_{t + 1})) \right], \label{eqn:J_I}
    \end{eqnarray}
    where $J_I$ is the expected return of sparse-rewards Pattern (I), $s$ is the state, $r$ is the reward function, $\pi$ is the policy, $N$ is the number of environments, and the $T$ is the length of the trajectory.

    There are three important functions for a gym-style environment:

    \begin{itemize}
        \item reset(): Set the selected nodes as an empty set.
        \item step(): Select the node with maximum Q-value and then add it to the set.
        \item reward(): Calculate the objective values over all simulation environments.
    \end{itemize}

    Take graph maxcut as an example, we present the Markov decision process (MDP).

    \begin{itemize}
        \item State $\mathcal{S}$: a set of selected nodes on a graph.

        \item Transition $\mathcal{S} \overset{a}{\longrightarrow} \mathcal{S}'$: is deterministic, and the new state $\mathcal{S}'$ will be $\mathcal{S} \bigcup \{ a \}$ if the action $a$ is taken based on the current state $\mathcal{S}$.

        \item Action $\mathcal{A}$: is to select a node in another set on a graph.

        \item Reward $R(\mathcal{S}, a)$: is the the new cut value after taking action $a$ (adding a node to the state $\mathcal{S}$) minus the current cut value.

        \item Policy $\pi(a|\mathcal{S})$: is to select a node $a$ to add to the the set or state $\mathcal{S}$, which obtains a reward $R(\mathcal{S}, a)$.
    \end{itemize}

    \subsection{Dense-rewards Pattern (II) for CO Environments}

    The objective function and gradient are

    \begin{eqnarray}
        && J_{II}(\theta) = \mathbb{E}\left[ \sum^N_{n = 1} \sum^T_{t = 1} f(s^n_t) \right], \label{eqn:J_{II}}
    \end{eqnarray}
    where $J_{II}$ is the expected return of dense-rewards Pattern (II), $f$ is the objective function, $N$ is the number of environments, and the $T$ is the length of the trajectory.

    We introduce four important functions \cite{dai2017S2V-DQN, sun2023iSCO} for a gym-style environment:
    \begin{itemize}
        \item reset(): Generate a random initial solution.
        \item step(): Search for better solutions based on the current solution. It has two sub-functions.
        \begin{itemize}
            \item sampling() is the sampling method.
            \item local\_search() returns a better solution by flipping some bits. It can improve the quality of the  current solution in a local domain.
        \end{itemize}
        \item pick\_good\_xs(): Select the good solutions in all parallel environments, where each environment returns exactly one good solution with corresponding objective value.
        \item obj(): Calculate the objective value.
    \end{itemize}

    Take graph maxcut as an example, we list the training  process.
    \begin{itemize}
        \item Initialize a random solution $\mathcal{S}$.
        \item Select some nodes and flip them, and obtain a new solution $\mathcal{S}'$, and then calculate the cut value $f'$. Execute the above operation for plenty of times. Through the sampling method to filter the samples. Use the local search method to improve the quality of samples, e.g., the cut value improves from $f'$ to $f''$.
        \item In each environment, reserve the sample with the maximum cut value.
        \item Update the gradient based on the reserved samples.
    \end{itemize}
    With respect to the objective to optimize for neural networks, we set it as the cut value plus a weighted entropy, and the temperature decreases with iterations. Finally, the algorithm converges and we obtain the maximum cut value.

    \section{Performance Evaluation} \label{sec:performance}

    The ILP and QUBO formulations of several typical CO problems are moved to the Appendix for limited pages. We implement our method on a Linux server with eight NVIDIA A6000 GPUs (48 GB memory) and four AMD EPYC 7773X 64-Core CPUs (2.74 GHz, 1024 GB). Distribution-wise approaches can also be used in the instance-wise scenario. Take graph maxcut as an example, we show the performance of instance-wise and distribution-wise scenarios. We use several datasets: Gset \footnote{Gset: \url{https://web.stanford.edu/~yyye/yyye/Gset/}}, and generated graphs in distributions: barabasi albert (BA), erdos renyi (ER).

    Considering of limited scope, we only show the results of two problems: graph maxcut and  tensor network contraction ordering (TNCO). The two problems can sufficiently reveal the effectiveness of GPU-based massively parallel environments. The problem definition for graph maxcut is shown in Sec.~\ref{sec:env}.

    The TNCO problem is defined as follows. Given a graph representing a tensor network, where a node represents a tensor, an edge represents a contraction operation, and the weight is the contraction cost defined as the number of multiplications. The goal is to find a contraction ordering path with minimum cost.

    \begin{figure}[htbp]
        \centering
        \includegraphics[width=0.43\textwidth]{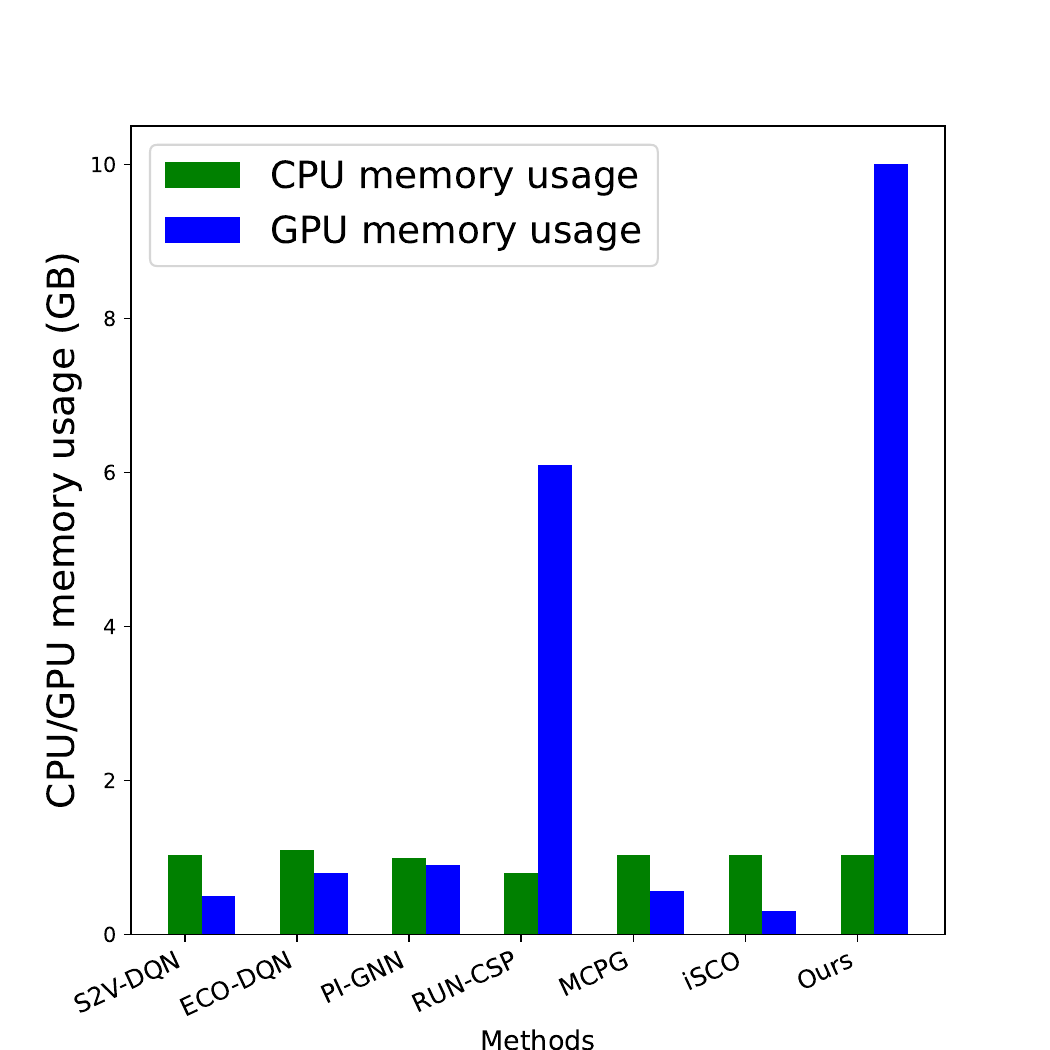}
        \caption{Comparison of the average GPU and CPU memory usage.}
        \label{fig:maxcutCpuGpuUsageParallel}
    \end{figure}

    Fig~\ref{fig:maxcutCpuGpuUsageParallel} presents a comparative analysis of the average GPU and CPU memory usage for the graph maxcut problem with 200 nodes. We see that the GPU memory usage of our method is much more than other methods, since we used transformers as policy networks.

    \subsection{Improving the Quality of Solutions}

    \begin{figure*}[htbp]
        \subfloat 
        {
            \begin{minipage}[t]{0.42\textwidth}
                \centering          
                \includegraphics[scale=0.399]{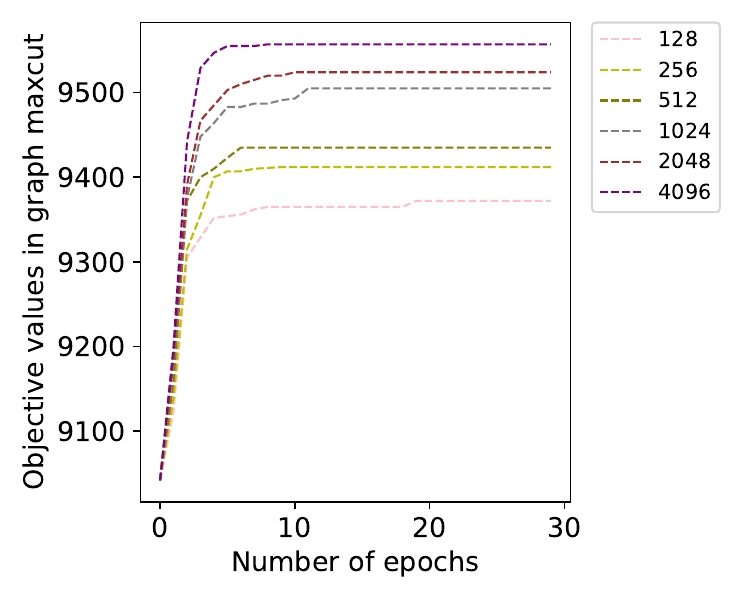}
            \end{minipage}
        } \hspace{0.15in}
        \subfloat 
        {
            \begin{minipage}[t]{0.52\textwidth}
                \centering      
                \includegraphics[scale=0.399]{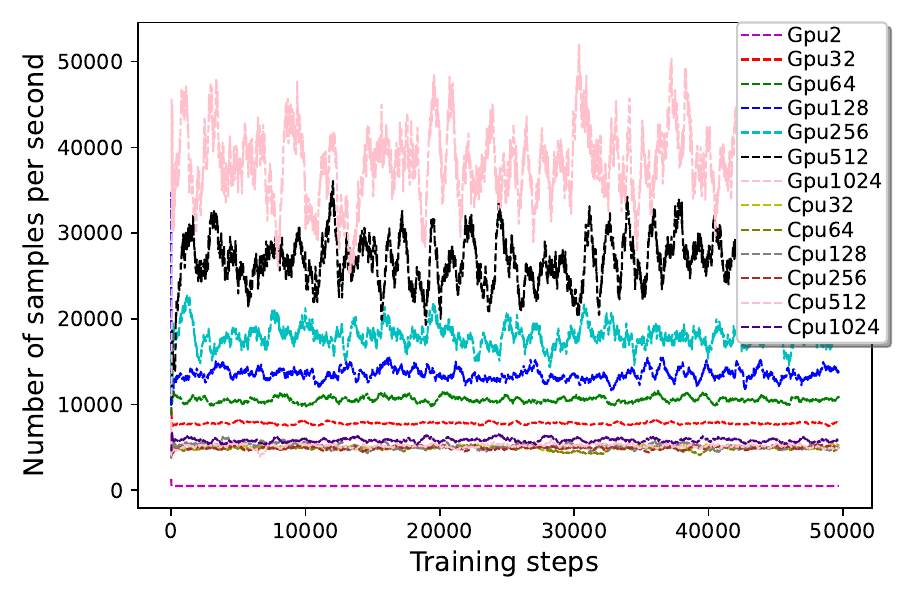}
            \end{minipage}
        }
        \caption{Objective values in graph maxcut vs. number of epochs in dense-rewards Pattern (II) (left), and sampling speed with different number of parallel environments in sparse-rewards Pattern (I) (right) for graph maxcut.} 
        \label{fig:objectives_epochs} 
    \end{figure*}


    \begin{figure*}[htbp]
        \subfloat 
        {
            \begin{minipage}[t]{0.40\textwidth}
                \centering          
                \includegraphics[scale=0.40]{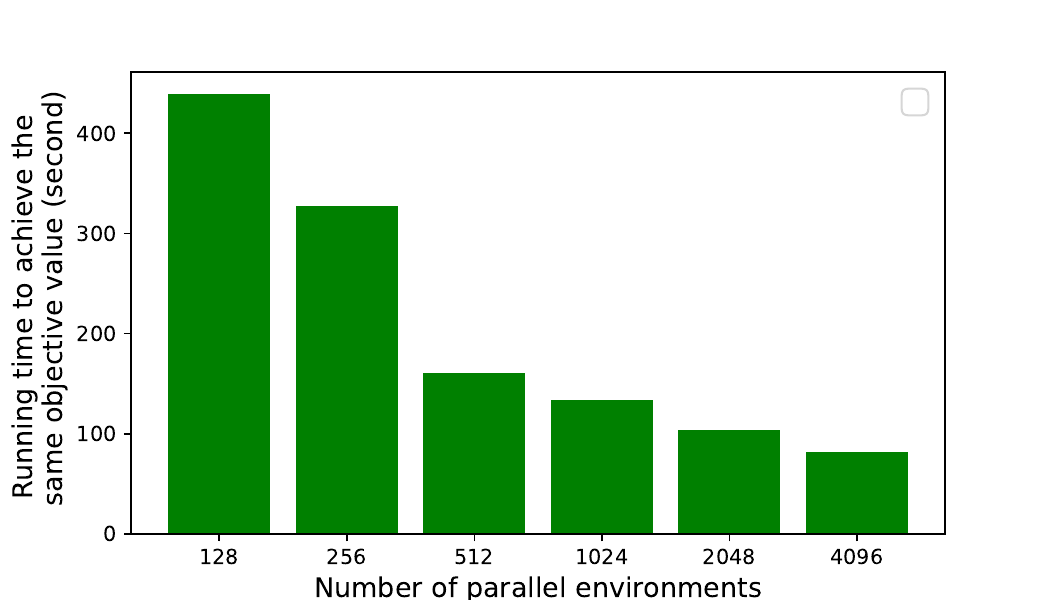}
            \end{minipage}
        } \hspace{0.19in}
        \subfloat 
        {
            \begin{minipage}[t]{0.40\textwidth}
                \centering      
                \includegraphics[scale=0.27]{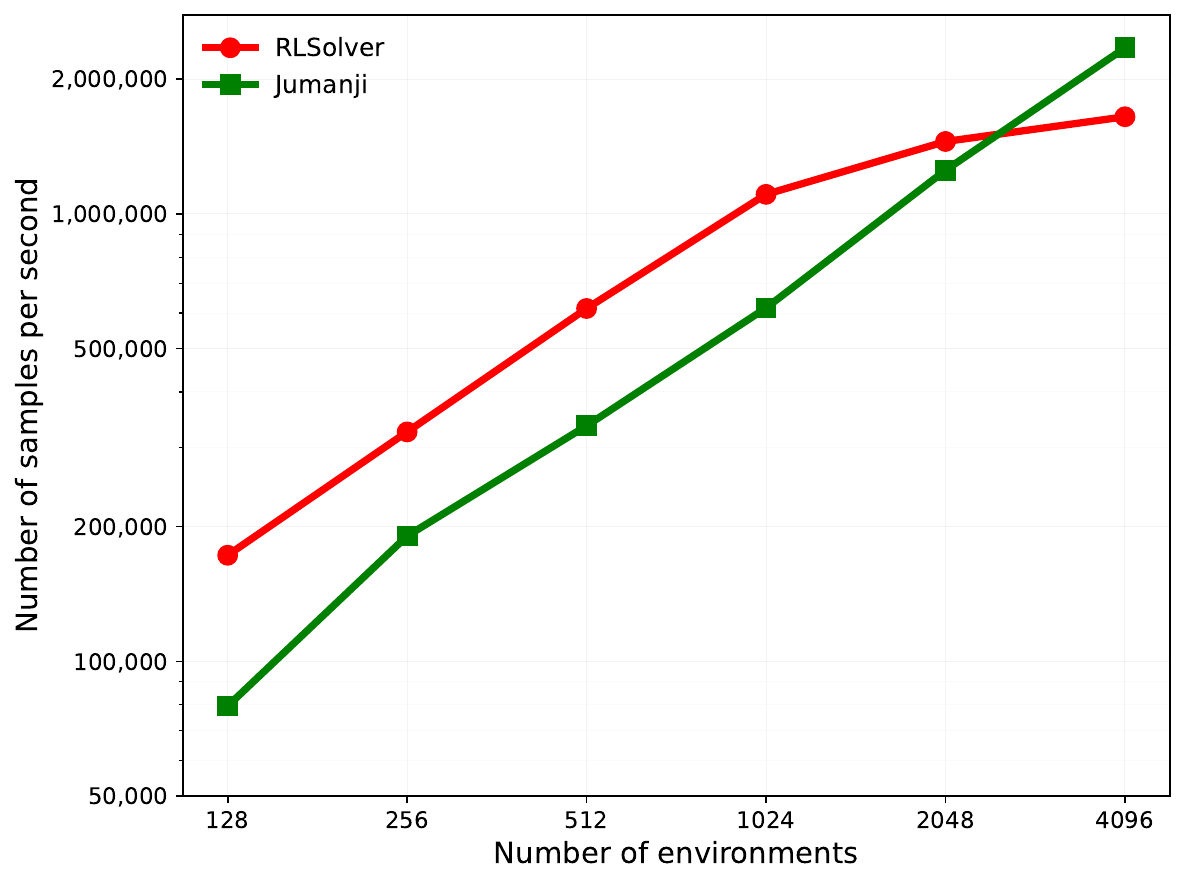}
            \end{minipage}
        }
        \caption{Number of parallel environments vs. running time in dense-rewards Pattern (II) (left), and sampling speed comparison (right).} 
        \label{fig:RunningTimeAndSamplingSpeed}  
    \end{figure*}

    GPU-based parallel environments can significantly improve the quality of solutions during training, since RL methods require many high-quality samples from the environments. Take graph maxcut as an example. We select G70 in the Gset dataset. The number of epochs ranges from 1 to 30, and the number of steps in each epoch is set to 24. The left part of Fig.~\ref{fig:objectives_epochs} shows the objective values vs. number of epochs with different number of GPU-based parallel environments in MCPG \cite{chen2023mcpg}, which belongs to dense-rewards Pattern (II). We see that, when the number of environments is small, the objective value is low, and the convergence is very also slow; however, when the number of environments is large, the highest objective value is approaching the best, and the convergence is very fast. Therefore, generally, the more parallel environments, the higher objective values, and the faster convergence.

    GPU-based parallel environments can significantly improve the sampling speed. The right part of Fig.~\ref{fig:objectives_epochs} shows the steps vs. number of samples per second with different number of GPU and CPU based parallel environments. The number CPU cores of the server is $64 \times 4 = 256$. We see that, if using more CPU-based environments, the number of sampling speed does not improve clearly. However, if using more GPU-based environments, the number of sampling speed improves significantly. By utilizing GPUs, the speedup with the most environments (4096) is at least two orders compared with that with the least environments (2).

    \subsection{Improving the Convergence Speed}

    The left part of Fig.~\ref{fig:RunningTimeAndSamplingSpeed} shows the number of parallel environments vs. running time to achieve the same objective value. We select the MCPG \cite{chen2023mcpg} in dense-rewards Pattern (II). We use 128, 256, 512, 1024, 2048, and 4096 environments on GPUs to test the convergence speed for graph maxcut on the graph G22. We see that, the more environments, the less running time, i.e., the faster convergence speed. Considering that the number of CPU cores is generally smaller than 128, we can use thousands of GPU cores for parallel environments to speed the convergence.

    \subsection{Improving the Sampling Speed}

    In the right part of Fig.~\ref{fig:RunningTimeAndSamplingSpeed}, we see that the sampling speed (number of samples per second) of RLSolver and Jumanji is almost the same. When the number of environments is smaller than 2048, the sampling speed of RLSolver is a little higher than Jumanji. However, when the number of environments is larger than 4096, the sampling speed of RLSolver is a little lower than Jumanji. The reason may be that the parallelization of Jax is a little better than pyTorch.

    \subsection{Results for Instance-wise Scenario}

    \subsubsection{Graph Maxcut Problem}

    In Table~\ref{tab:maxcut_result_BA}, we selected 10 instances in each dataset, and we implemented 11 algorithms: Greedy (Approximation ratio = 2), SDP (Approximation ratio = $\frac{1}{0.878}$), simulated annealing (SA), genetic algorithm (GA), Gurobi (QUBO) \footnote{Gurobi: \url{https://www.gurobi.com}}, S2V-DQN \cite{dai2017S2V-DQN} in sparse-rewards Pattern (I), physical-inspired GNN (PI-GNN) \cite{schuetz2022combinatorial} in sparse-rewards Pattern (I), iSCO \cite{sun2023iSCO} in dense-rewards Pattern (II), dREINFORCE \cite{liu2024quantum} in dense-rewards Pattern (II), MCPG \cite{chen2023mcpg} in dense-rewards Pattern (II), and Jumanji \cite{bonnet2023jumanji_RL} in sparse-rewards Pattern (I). Considering that Jumanji has not implemented the RL method for the graph maxcut problem, we implemented it using the A2C algorithm \cite{mnih2016A2C} with GPU-based parallel environments, following the codes of TSP in Jumanji. With respect to the Gurobi method (running for 1 hour), and it is more easily to obtain better results using QUBO than MILP; therefore, we only present the results using QUBO. The best objective value is denoted by boldface. The results on ER and PL distributions are moved to the Appendix.

    \begin{table*}[htbp]
        \tiny
        \centering
        \caption{Objective values for graph maxcut on BA distribution in instance-wise scenario}
        \begin{tabularx}{\textwidth}
        {
            |p{\dimexpr.060\linewidth-2\tabcolsep-1.3333\arrayrulewidth}
            |p{\dimexpr.065\linewidth-2\tabcolsep-1.3333\arrayrulewidth}
            |p{\dimexpr.070\linewidth-2\tabcolsep-1.3333\arrayrulewidth}
            |p{\dimexpr.070\linewidth-2\tabcolsep-1.3333\arrayrulewidth}
            |p{\dimexpr.070\linewidth-2\tabcolsep-1.3333\arrayrulewidth}
            |p{\dimexpr.080\linewidth-2\tabcolsep-1.3333\arrayrulewidth}
            |p{\dimexpr.0956\linewidth-2\tabcolsep-1.3333\arrayrulewidth}
            |p{\dimexpr.0926\linewidth-2\tabcolsep-1.3333\arrayrulewidth}
            |p{\dimexpr.0966\linewidth-2\tabcolsep-1.3333\arrayrulewidth}
            |p{\dimexpr.1076\linewidth-2\tabcolsep-1.3333\arrayrulewidth}
            |p{\dimexpr.0966\linewidth-2\tabcolsep-1.3333\arrayrulewidth}
            |p{\dimexpr.0926\linewidth-2\tabcolsep-1.3333\arrayrulewidth}
            |
        }
            \hline
            Nodes & Greedy & SDP & SA & GA &   Gurobi & S2V-DQN & PI-GNN & iSCO & dREINFORCE & MCPG & Jumanji \\
            &  &  &  &  & & (Pattern I) & (Pattern I) &  (Pattern II) & (Pattern II) & (Pattern II) & (Pattern I) \\
            \hline
            $100$ & 271.3 & 272.5 & 272.6 & $\bm{283.7}$ & $\bm{283.7}$ & 283.1 & 273.0 & $\bm{283.7}$ & $\bm{283.7}$ & $\bm{283.7}$ & $\bm{283.7}$ \\
            \hline
            $200$ & 546.9 & 552.9 & 552.0 & 582.9 & $\bm{583.0}$ & 580.8 & 560.6 & 581.5 &  $\bm{583.0}$ & $\bm{583.0}$ & $\bm{583.0}$\\
            \hline
            $300$ & 833.2 & 839.3 & 834.7 & $\bm{880.4}$ & $\bm{880.4}$ & 875.1 & 846.3 & 877.2 &  $\bm{880.4}$ & $\bm{880.4}$ & $\bm{880.4}$\\
            \hline
            $400$ & 1112.1 & 1123.9 & 1116.4 & 1180.9 & 1180.4 & 1175.3 & 1174.6 & 1176.5 & 1179.5 & $\bm{1181.9}$ & $\bm{1181.9}$ \\
            \hline
            $500$ & 1383.8 & 1406.3 & 1387.7 & 1477.7 & 1476.0 & 1453.4 & 1436.8 & 1471.3 & $\bm{1478.3}$ & $\bm{1478.3}$ & 1471.3\\
            \hline
            $600$ & 1666.7 & 1701.2 & 1670.6 & 1780.3 & 1777.0 & 1730.7 & 1768.5 & 1771.0 & 1778.6  & $\bm{1781.5}$ & 1779.2\\
            \hline
            $700$ & 1961.9 & 1976.7 & 1966.0 & 1989.2 & 2071.2 & 2038.9 & 1989.4 & 2070.2 & $\bm{2076.6}$ & $\bm{2076.6}$ & 2071.3\\
            \hline
            $800$ & 2237.9 & 2268.8 & 2244.9 & 2375.5 & 2358.9 & 2333.7 & 2365.9 & 2366.9 &  $\bm{2377.8}$ & 2372.9 & 2373.4 \\
            \hline
            $900$ & 2518.1 & 2550.3 & 2524.8 & 2670.1 & 2658.3 & 2614.9 & 2539.7 & 2662.4 & 2670.1 & $\bm{2670.6}$ & 2671.2 \\
            \hline
            $1000$ & 2793.8 & 2834.3 & 2800.8 & 2967.9 & 2950.2 & 2906.3 & 2846.8 & 2954.0 &  $\bm{2968.7}$ & $\bm{2968.7}$ & 2951.4\\
            \hline
        \end{tabularx}
        \label{tab:maxcut_result_BA}
    \end{table*}

    \begin{table*}[htbp]
        \tiny
        \centering
        \caption{Objective values for graph maxcut on the Gset dataset in instance-wise scenario.}
        \begin{tabularx}{\textwidth}
        {
            |p{\dimexpr.060\linewidth-2\tabcolsep-1.3333\arrayrulewidth}
            |p{\dimexpr.070\linewidth-2\tabcolsep-1.3333\arrayrulewidth}
            |p{\dimexpr.070\linewidth-2\tabcolsep-1.3333\arrayrulewidth}
            |p{\dimexpr.070\linewidth-2\tabcolsep-1.3333\arrayrulewidth}
            |p{\dimexpr.070\linewidth-2\tabcolsep-1.3333\arrayrulewidth}
            |p{\dimexpr.080\linewidth-2\tabcolsep-1.3333\arrayrulewidth}
            |p{\dimexpr.0956\linewidth-2\tabcolsep-1.3333\arrayrulewidth}
            |p{\dimexpr.0926\linewidth-2\tabcolsep-1.3333\arrayrulewidth}
            |p{\dimexpr.0966\linewidth-2\tabcolsep-1.3333\arrayrulewidth}
            |p{\dimexpr.1076\linewidth-2\tabcolsep-1.3333\arrayrulewidth}
            |p{\dimexpr.0966\linewidth-2\tabcolsep-1.3333\arrayrulewidth}
            |p{\dimexpr.0926\linewidth-2\tabcolsep-1.3333\arrayrulewidth}
            |
        }
            \hline Graph & Nodes & Edges &  BLS  & DSDP & KHLWG  & RUN-CSP & PI-GNN  & iSCO &  dREINFORCE  & MCPG & Jumanji \\
            &  & & & & & & (Pattern I) & (Pattern II) & (Pattern II) & (Pattern II) & (Pattern I) \\
            \hline G14 & $800$ & $4694$ & $\bm{3064}$ & - & $2922$ & $3061$ & $2943$ & $3056$   & $\bm{3064}$ & $\bm{3064}$ & $\bm{3064}$ \\
            G15 & 800 & 4661 & $\bm{3050}$ & $2938$ & $\bm{3050}$ & $2928$ & $2990$ & $3046$ & $\bm{3050}$ & $\bm{3050}$ & $2979$\\
            G22 & $2000$ & $19990$ & $\bm{13359}$ & $12960$ & $\bm{13359}$ & $13028$ & $13181$ & $13289$ & $\bm{13359}$ & $\bm{13359}$ & $13261$\\
            G49 & $3000$ & $6000$ & $\bm{6000}$ & $\bm{6000}$ & $\bm{6000}$ & $\bm{6000}$ & $5918$ & $5940$ & $\bm{6000}$ & $\bm{6000}$  & $5987 $\\
            G50 & $3000$ & $6000$ & $\bm{5880}$ & $\bm{5880}$ & $\bm{5880}$ & $\bm{5880}$ & $5820$ & $5874$ &
            $\bm{5880}$ &$\bm{5880}$& $5872$ \\
            G55 & $5000$ & $12468$ & $10294$ & $9960$ & $10236$ & $10116$ & $10138$ & $10218$ & $\bm{10298}$ & $10296$ & $10283$ \\
            G70 & $10000$ & $9999$ & $9541$ & $9456$ & $9458$ & - & $9421$ & $9442$ & $\bm{9586}$ & $9578$ & $9554$ \\
            \hline
        \end{tabularx}
        \label{tab:maxcut_result_gset}
    \end{table*}

    Table~\ref{tab:maxcut_result_gset} presents the results of 9 approaches in seven instances from Gset: breakout local search (BLS) \cite{benlic2013breakout}, SDP (DSDP) \cite{choi2000solving},  Tabu search (KHLWG) \cite{kochenberger2013solving}, recurrent GNN (RUN-CSP) \cite{toenshoff2021graph}, PI-GNN \cite{schuetz2022combinatorial}, iSCO \cite{sun2023iSCO}, dREINFORCE \cite{liu2024quantum}, MCPG \cite{chen2023mcpg}, and Jumanji \cite{bonnet2023jumanji_RL}. We see that dREINFORCE and MCPG demonstrate clearer advantages over S2V-DQN and DSDP, especially in larger instances. We can also see the advantages of RL methods compared with conventional methods, such as the high quality of solutions and scalability.



    \subsubsection{TNCO Problem}

    \begin{table}[h]
        \tiny
        \centering
        \caption{Total flop count in tensor-train network of various sizes. The compared methods are OE Greedy \cite{daniel2018opt}, CTG Greedy \cite{gray2021hyper}, and CTG Kahypar \cite{gray2021hyper}.}
        \begin{tabular}{|c|ccccc|}
            \hline Size & OE Greedy  &  CTG Greedy  & CTG Kahypar & dREINFORCE & MCPG\\
            & & & & (Pattern II)  & (Pattern II)  \\
            \hline N=100 & $30.927$ & $30.705$ & $30.710$ & $\bm{30.404}$ & $\bm{30.404}$ \\
            N=200 & $61.030$  & $60.808$ & $60.810$ & $\bm{60.507}$ & $\bm{60.507}$\\
            N=400 & $121.236$  & $121.014$ & $121.010$ & $\bm{120.713}$ & $120.968$ \\
            N=600 & $181.442$  & $181.220$ & $181.220$ & $\bm{180.919}$ & $180.976$  \\
            N=800 & $241.648$  & $241.426$ & $241.430$ & $\bm{241.125}$  & $\bm{241.125}$ \\
            N=1000 & $301.854$  & $301.632$ & $301.630$ & $\bm{301.331}$  & $301.937$\\
            N=1500 & -  & - & $452.150$ & $\bm{451.846}$ & $451.925$  \\
            N=2000&- & - & $602.660$ & $\bm{602.361}$ & $602.571$\\
            \hline
        \end{tabular}
        \label{exp_table_tensor-train}
    \end{table}

    \begin{table*}[htbp]
        \tiny
        \centering
        \caption{Total flop count in Sycamore circuit of various cycles. The compared methods are OE Greedy \cite{daniel2018opt}, CTG Greedy \cite{gray2021hyper}, CTG Kahypar \cite{gray2021hyper}, AC-QDP \cite{huang2020classical}, and RL-TNCO \cite{meirom2022optimizing}.}
        \begin{tabular}{|c|ccccccc|}
            \hline Cycles & OE Greedy  &  CTG Greedy  & CTG Kahypar &AC-QDP& RL-TNCO & dREINFORCE  & MCPG \\
            & & & & & & (Pattern II) & (Pattern II) \\
            \hline m=12 & $17.795$ & $17.065$ & $13.407$& $13.037$ &$10.736$ & $\bm{10.117}$ & $\bm{10.117}$\\
            m=14 & $19.679$  & $19.281$ & $14.149$ & $13.851$ & $12.869$ & $\bm{12.029}$ & $12.726$\\
            m=16 & $25.889$  & $23.152$ & $17.013$ & $17.061$& - &$\bm{13.967}$ &$14.532$ \\
            m=18 & $26.793$  & $23.569$ & $17.681$ & $17.412$&-& $\bm{17.113}$ & $\bm{17.113}$ \\
            m=20 & $26.981  $  & $25.622$ & $18.825$ & $18.823$& $18.543$ & $\bm{18.158}$ & $18.17$\\
            \hline
        \end{tabular}
        \label{exp_table_sycamore}
    \end{table*}


    The experimental results are shown in Tab.~\ref{exp_table_tensor-train} and Tab.~\ref{exp_table_sycamore}. The float counts are measured by taking $\log_{10}$. Tab.~\ref{exp_table_tensor-train} shows the contraction cost for the tensor-train network with nodes $N = 100, ..., 20000$. dREINFORCE achieves a reduction of $0.35$ order over the SOTA method CTG Kahypar \cite{gray2021hyper}. Tab.~\ref{exp_table_sycamore} shows the contraction cost for the Sycamore network with  $53$ qubits and cycles $m=12, 14, 16, 18, 20$. dREINFORCE achieves a reduction of orders 3.289, 2.120, 3.046, 0.568, and 0.667 over the SOTA method CTG Kahypar \cite{gray2021hyper}. MCPG performs a little worse than dREINFORCE in most instances while the same as dREINFORCE in 2 $\sim$ 3 instances.

    \subsection{Results for Distribution-wise Scenario}

    In each dataset, we selected 30 instances. To clearly show the comparisons, we introduce a metric: Alg1\#Alg2 = $\frac{\text{obj1} - \text{obj2}} {\text{obj2}}$, which is the increasing ratio of the objective value of Alg1 compared with Alg2.


    \begin{table*}[htbp]
        \tiny
        \scriptsize
        \centering
        \caption{Objective values for graph maxcut on BA distribution in distribution-wise scenario}
        \begin{tabular}{|c|c|c|c|c|c|}
            \hline \#Nodes & dREINFORCE  & Gurobi & dREINFORCE\#Gurobi & S2V-DQN\#Gurobi &  dREINFORCE\#S2V-DQN \\
            \hline 100 & 283.7  & 283.7    & 0     & -1.63\% (100 $\sim$ 200) & 1.63\% \\
            \hline 200 & 583.27 & 583.27   & 0      & -1.79\% (200 $\sim$ 300) & 1.79\% \\
            \hline 300 & 880.43 & 880.43   & 0      & -1.63\% (300 $\sim$ 400) & 1.63\%\\
            \hline 400 & 1179.70 & 1179.17 & 0.0452\% & -1.03\% (400 $\sim$ 500) & 1.08\% \\
            \hline 500 & 1479.53 & 1477.60 & 0.131\% & -1.63\% (500 $\sim$ 600) & 1.76\%\\
            \hline 1000 & 2970.50 & 2952.20 & 0.487\% & -2.38\% (1000 $\sim$ 1200) & 2.87\%\\
            \hline 1100 & 3265.73 & 3250.17 & 0.264\% & -2.38\% (1000 $\sim$ 1200) & 2.64\%\\
            \hline 1200 & 3557.93 & 3547.07 & 0.392\% & -2.38\% (1000 $\sim$ 1200) & 2.77\% \\
            \hline 2000 & 5964.41 & 5912.97 & 0.87\% & - & - \\
            \hline 3000 & 8954.70 & 8873.07 & 0.92\% & - & - \\
            \hline
        \end{tabular}
        \label{tab:maxcut_result_BA_distr}
    \end{table*}

    \begin{table*}[htbp]
        \tiny
        \scriptsize
        \centering
        \caption{Objective values for graph maxcut on ER distribution in distribution-wise scenario}
        \begin{tabular}{|c|c|c|c|c|c|}
            \hline \#Nodes & dREINFORCE  & Gurobi & dREINFORCE\#Gurobi & S2V-DQN\#Gurobi &  dREINFORCE\#S2V-DQN \\
            \hline 100 & 507.83  & 507.83    & 0  & -0.05\% (100-200) & 0.05\% \\
            \hline 200 & 1858.93 & 1856.13   & 0.151\% & -1.05\% (200 $\sim$ 300)& 1.20\% \\
            \hline 300 & 4063.20 & 4062.93   & 0 & -2.65\% (300 $\sim$ 400)& 2.66\%\\
            \hline 400 & 7042.10 & 7041.67   & 0 & -3.59\% (400 $\sim$ 500)& 3.60\% \\
            \hline 500 & 10862.30 & 10862.40 & 0 & -5.77\% (500 $\sim$ 600)& 5.77\% \\
            \hline 1000 & 41735.16 & 41765.87 & -0.0735\% & -5.07\% (1000 $\sim$ 1200) & 5.00\%\\
            \hline 1100 & 50219.47 & 50286.8 & -0.134\% & -5.07\% (1000 $\sim$ 1200) & 4.94\%\\
            \hline 1200 & 59506.30 & 59561.83 & -0.093\% & -5.07\% (1000 $\sim$ 1200) & 4.98\%\\
            \hline 2000 & 163637.97 & 162162.30 & 0.91\% & - & - \\
            \hline 3000 & 363228.49 & 359632.17 & 1.00\% & - & - \\
            \hline
        \end{tabular}
        \label{tab:maxcut_result_ER_distr}
    \end{table*}

    From Tab.~\ref{tab:maxcut_result_BA_distr} and Tab.~\ref{tab:maxcut_result_ER_distr}, we see that, with the support of GPU-based massively parallel environments, the scale of trained graphs and the quality of solutions are improved. For the graphs with nodes ranging from 100 to 1200 nodes, the objective value obtained by inference (100 $\sim$ 200 seconds) is almost the same as Gurobi (running for 1 hour), and improved by 0.05\% $\sim$ 5\% compared with SOTA distribution-wise approach S2V-DQN \cite{dai2017S2V-DQN}. For the graphs with nodes ranging from 2000 to 3000 nodes, the objective value obtained by inference is improved by about 1\% compared with Gurobi. The scale of trained graphs for distribution-wise approaches is 2000$\sim$3000 nodes, and is improved by one order compared with 50$\sim$100 nodes of current research works \cite{dai2017S2V-DQN, drakulic2024BQ-NCO}.

    The reasons why GPU-based massively parallel environments supported approach (dREINFORCE) has better performance (in terms of size of graphs and quality of solutions) than S2V-DQN and Gurobi are as follows. First, by using massively parallel environments, we can obtain a large number of samples for training. Second, the obtained samples are of high-quality since RL has powerful search skills with the help of GPUs, so better policy can be obtained. Moreover, we use several tricks to improve the quality of solutions, e.g., sampling algorithms. Gurobi may obtain worse solutions when the size of problems increases, since its knowledge/heuristic may not work well in larger instances. Third, we use graph auto-encoder \cite{kipf2016graph-auto-encoder, fan2021graph-auto-encoder} to learn the topology and meaningful representations of graphs, and use decoder to predict the probability distribution. 


    \section{Conclusion} \label{sec:Conclusion}

    We noticed that low sampling speed is a bottleneck for large-scale combinatorial optimization (CO) problems using reinforcement learning (RL) algorithms; therefore, we propose to use GPU-based massively parallel environments to speed up the sampling process. We build a benchmark, targeting on distribution-wise approaches, using GPU-based massively parallel environments (say up to 32,768 environments). The results demonstrate that the sampling speed is increased by at least two orders. The scale (i.e., number of nodes) of trained problems in distribution-wise approaches increases one order, and the performance is almost the same as Gurobi (running for 1 hour) and better than the SOTA distribution-wise approach. However, if the CO environments are very complicated, the operations on tensors may be hard and they require large memory for GPUs. That is, more GPUs are required. We only implemented GPU-based parallel environments on typical CO problems, and the implementation on real-world complicated CO problems will be done in the future.

\clearpage
\appendix

\providecommand{\argmin}{\operatorname*{arg\,min}}
\providecommand{\subsubsubsection}[1]{\paragraph{#1}}

\newcommand{\scale}{0.5}

\subsection{Typical CO Problems}

We list ILP and QUBO formulations for several typical CO problems in the following table.
\begin{table}[tbh]
\small
\centering
\caption{Typical CO problems.}
    \begin{tabular}{|c|c|}
        \hline 
        \textbf{Category} & \textbf{CO problems} \\
        \hline
        Partitioning & Graph maxcut \\
        \hline
        Hamiltonian cycle & TSP \\
        \hline
        Coloring & Graph coloring \\
        \hline
        Finance & Portfolio optimization  \\
        \hline
        Quantum & \makecell{Tensor network contraction ordering\\ (TNCO)}  \\
        \hline
        Covering & Maximum independent set (MIS) \\ 
        \hline
    \end{tabular}
    \label{tab:TypicalCOProblems}
\end{table}

\subsection{Results for Traveling Salesman Problem (TSP)}

The traveling salesman problem (TSP) aims to minimize the total length of route that visits each city exactly once and returns to the origin city. 

\subsubsection{Instance-wise Scenario}

We selected 37 TSPLIB instances with the number of city nodes ranging from 51 to 318. We implemented several algorithms: S2V-DQN \cite{dai2017S2V-DQN}, PI-GNN \cite{schuetz2022combinatorial}, iSCO \cite{sun2023iSCO},  dREINFORCE \cite{liu2024quantum}, and MCPG \cite{chen2023mcpg}. In TSP, the smaller the objective value, the better. 

Table.\ref{tab:tsp_result} shows the performance of TSP. We see that the massively parallel environments supported method (dREINFORCE) achieves the same or better performance as the SOTA methods. S2V-DQN achieves the best performance in only one instance. Jumanji achieves the best performance in seven instances.  The performances of PI-GNN, and iSCO are generally worse than dREINFORCE and MCPG.

    
    
    
    
    
    
        
    
        
        
        
        
        
        
        
        
        
        
    
    


\subsubsection{Distribution-wise Scenario}

We compare our methods with POMO \cite{kwon2020POMO}, and two heuristic algorithms, Concorde \cite{Applegate2007} and Lin-Kernighan-Helsgaun (LKH-3) \cite{Helsgaun2017}. The two methods of POMO are denoted by AM-greedy and AM-sampling, since all POMO methods use the policy network named attention model (AM). In AM-greedy, a deterministic trajectory is obtained using argmax on the policy. While in AM-sampling, many trajectories are sampled following the probabilistic policy. 

The training dataset consists of 100,000 randomly generated TSP instances, with the number of nodes set to 50 and 100, and node coordinates uniformly distributed in the unit square $[0,1) \times [0,1)$. We independently generated 1,000 test instances using different random seeds. For RL-based methods, we uniformly set the model training to 300 epochs.

\begin{figure}[htbp]
    \centering
    \includegraphics[width=0.40\textwidth]{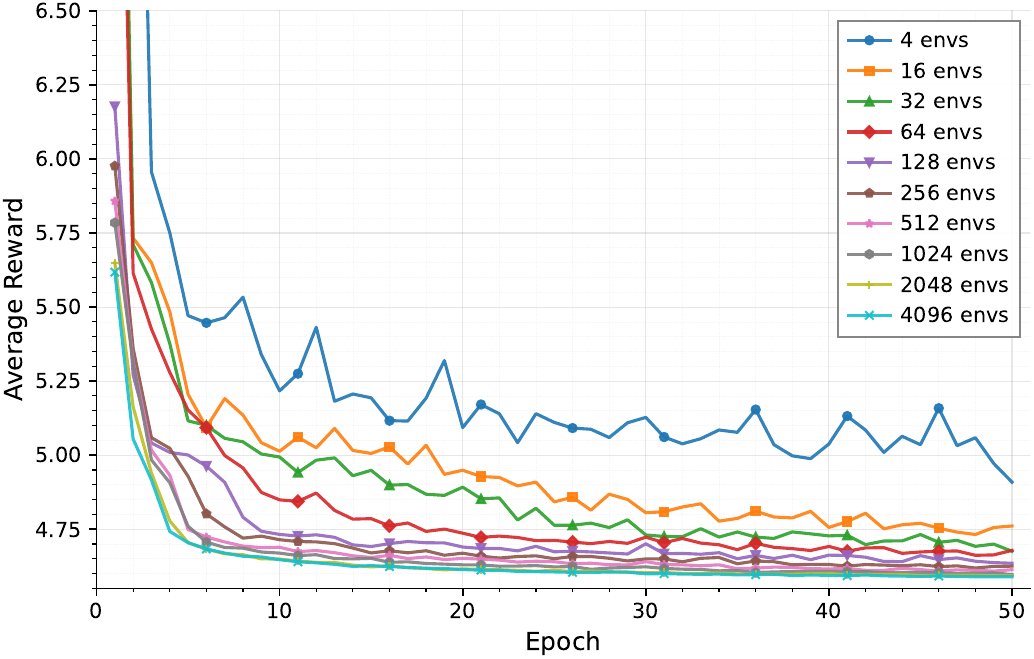}
    \caption{Performance with different numbers of GPU parallel environments}
    \label{fig:TSPNumEnvsDuration}
\end{figure}

The experimental results are shown in Table \ref{tab:tsp_results}. In terms of solution quality, our method achieves gaps of 0.45\%, and 1.92\% on TSP50 and TSP100, respectively. All of them are better than or close to AM-sampling and significantly better than AM-greedy. More importantly, our method demonstrates a significant advantage in solution speed, being much faster than AM-sampling and OR solvers. Fig~\ref{fig:TSPNumEnvsDuration} indicates that increasing the number of GPU parallel environments improves performance significantly. 

\begin{table}[htbp]
    \tiny
    \centering
    \caption{Objective values for TSP on the TSPLIB dataset in instance-wise scenario.}
    \begin{tabular}{|c|c|ccccc|}
        \hline Instance & LKH & S2V-DQN & PI-GNN & iSCO & Ours & MCPG  \\
        \hline & & Pattern I & Pattern I & Pattern II & Pattern II & Pattern II  \\
        \hline eil51 & 426 & 439 & 445 & $\bm{428}$ & $\bm{428}$ & $\bm{428}$   \\
        \hline berlin52 & 7542 & $\bm{7542}$ & 7657 & $\bm{7542}$ & $\bm{7542}$ & $\bm{7542}$   \\
        \hline st70 & 675 & 696 & 690 & $\bm{682}$ & $\bm{682}$ & $\bm{682}$   \\
        \hline eil76 & 538 & 564 & 575 & $\bm{553}$ & $\bm{553}$ & $\bm{553}$  \\
        \hline pr76 & 108159 & 108446 & 108536 & 108437 & $\bm{108405}$ & $\bm{108405}$  \\
        \hline rat99 & 1211 & 1280 & 1291 & 1272 & $\bm{1260}$ & $\bm{1260}$  \\
        \hline kroA100 & 21282 & 21897 & 21905 & 21886 & $\bm{21863}$ & $\bm{21863}$   \\
        \hline kroB100 & 22141 & 22692 & 22783 & 22634 & $\bm{22607}$ & $\bm{22607}$   \\
        \hline kroC100 & 20749 & 21074 & 21631 & 21014 & $\bm{21004}$ & $\bm{21004}$ \\
        \hline kroD100 & 21294 & 22102 & 22304 & 22107 & $\bm{22019}$ & $\bm{22019}$   \\
        \hline kroE100 & 22068 & 22913 & 22978 & 22869 & $\bm{22803}$ & $\bm{22803}$  \\
        \hline rd100 & 7910 & 8159 & 8189 & 8153 & 8132 & $\bm{8114}$ \\
        \hline eil101 & 629 & 659 & 669 & 702 & $\bm{651}$ & $\bm{651}$  \\
        \hline lin105 & 14379 & 15023 & 15236 & 15014 & $\bm{14856}$ & 14907 \\
        \hline pr107 & 44303 & 45113 & 45234 & 45013 & $\bm{44728}$ & 44765  \\
        \hline pr124 & 59030 & 61623 & 61614 & 61514 & $\bm{61137}$ & 61185   \\
        \hline bier127 & 118282 & 121576 & 122354 & 120367 & 120637 & $\bm{120139}$   \\
        \hline ch130 & 6110 & 6270 & 6394 & 6231 & $\bm{6215}$ & 6238 \\
        \hline pr136 & 96772 & 99474 & 99356 & 99136 & 98075 & $\bm{98013}$  \\
        \hline pr144 & 58537 & 59436 & 59487 & 59415 & $\bm{59137}$ & $\bm{59137}$  \\
        \hline ch150 & 6528 & 6985 & 6992 & 6834 & $\bm{6746}$ & 6784  \\
        \hline kroA150 & 26524 & 27888 & 27956 & 27726 & 27162 & $\bm{27134}$  \\
        \hline kroB150 & 26130 & 27209 & 28413 & 27135 & $\bm{27027}$ & 27109   \\
        \hline pr152 & 73682 & 75283 & 77468 & 77368 & $\bm{74337}$ & $\bm{74337}$   \\
        \hline u159 & 42080 & 45433 & 45624 & 44632 & $\bm{43501}$ & 43952   \\
        \hline rat195 & 2323 & 2581 & 2674 & 2551 & $\bm{2529}$ & $\bm{2529}$  \\
        \hline d198 & 15780 & 16453 & 16654 & 16231 & $\bm{16018}$ & 16237  \\
        \hline kroA 200 & 29368 & 30965 & 31632 & 30826 & $\bm{30537}$ & 30621 \\
        \hline kroB200 & 29437 & 31692 & 31953 & 31321 & 31189 & $\bm{31024}$ \\
        \hline tsp225 & 3916 & 4154 & 4161 & 4109 & $\bm{3967}$ & 4013 \\
        \hline pr226 & 80369 & 81873 & 819362 & 81632 & 81031 & $\bm{80510}$   \\
        \hline gil262 & 2378 & 2537 & 2561 & 2536 & 2487  & $\bm{2485}$ \\
        \hline pr264 & 49135 & 52364 & 52961 & 52120 & $\bm{52018}$ & 52115   \\
        \hline a280 & 2579 & 2867 & 2931 & 2861 & $\bm{2759}$ & 2768 \\
        \hline pr299 & 48191 & 51895 & 52136 & 51134 & 50107 & $\bm{49357}$   \\
        \hline lin318 & 42029 & 45375 & 45057 & 45653 & 44069 & $\bm{44068}$    \\
        \hline linhp318 & 41345 & 45444 & 45647 & 44362 & $\bm{43246}$ & 43627    \\
        \hline
    \end{tabular}
    \label{tab:tsp_result}
\end{table}

\begin{table}[htbp]
\tiny
\caption{Objective values of TSP in distribution-wise scenario.}
\label{tab:tsp_results}
\vskip 0.15in
\begin{center}
\begin{small}
\setlength{\tabcolsep}{3.5pt} 
\begin{tabular}{l@{\hspace{8pt}}ccc@{\hspace{8pt}}ccc}
\toprule
& \multicolumn{3}{c}{TSP50} & \multicolumn{3}{c}{TSP100} \\
\cmidrule(r){2-4} \cmidrule(r){5-7} 
Method &  Obj & Gap (\%) & Time (ms) & Obj & Gap (\%) & Time (ms) \\
\midrule
LKH3 &  5.687 & 0.00 & 80.0 & 7.754 & 0.00 & 390.0 \\
Concorde & 5.687 & 0.00 & 28.0 & 7.754 & 0.00 & 60.0 \\
\midrule
AM-greedy &  5.777 & 1.59 & 0.50 & 8.086 & 4.28 & 0.72 \\
AM-sampling &  5.713 & 0.46 & 17.0 & 7.931 & 2.29 & 62.7 \\
Ours &  \textbf{5.712} & \textbf{0.45} & \textbf{1.37} & \textbf{7.903} & \textbf{1.92} & \textbf{2.81} \\
\bottomrule
\end{tabular}
\end{small}
\end{center}
\end{table}

Integer linear programming (ILP) is a standard formulation of combinatorial optimization problems \cite{ibaraki1976integer}. It has the \textit{canonical form}:
\begin{equation}\label{IP_formulation}
\begin{split}
    \min &~ \bm{c}^T \bm{x} \\
    \text{s.t.}~&\bm{A} \bm{x} \leq \bm{b}, \\
    &\bm{x} \geq 0, \\
    & \bm{x} \in \mathbb{Z}^n,
\end{split}
\end{equation}
where $\bm{x}$ is a vector of $n$ decision variables, $\bm{c}$ is a vector of $n$ coefficients for $\bm{x}$ in the objective function, $\bm{A} \in \mathbb{R}^{m \times n}$ and $\bm{b} \in \mathbb{R}^m$ together denote $m$ linear constraints, and $\bm{x} \in \mathbb{Z}^n$ implies that we are interested in integer solutions. Let $\bm{x}^*$ denote the optimal solution and $f^*$ denote the corresponding objective value. Only a few problems such as portfolio optimization is quadratic programming, which will be described later.

With respect to QUBO or Ising model, we consider a 1D Ising model with a ring structure and an external magnetic field $\bm{h}_i$, there are $N$ nodes with $(N + 1) = 1 ~\text{mod}~ N$; a node $i$ has a spin $\bm{s}_i \in \{ +1, -1 \}$ (where $+1$ for up and $-1$ for down). Two adjacent sites $i$ and $i + 1$ have an energy $\bm{w}_{i, i + 1}$ or $-\bm{w}_{i, i + 1}$ if they have the same direction or different directions, respectively.

The whole system will evolve into the ground state with the minimum Hamiltonian  \cite{cipra1987introduction} :
\begin{eqnarray}\label{ising_hamiltonian}
&& \argmin_{\bm{s}}~ f(\bm{x}) = \underbrace{- \sum^N_{i = 1} \bm{h}_i \bm{s}_i}_{f_A} ~~ + \alpha~~~ \underbrace{\, \sum^N_{i = 1} - \bm{w}_{i, i+1} \bm{s}_i \bm{s}_{i+1} }_{f_B},
\end{eqnarray}
where $\alpha$ is a weight, $f_A$ is defined on each node's effect on its own, and $f_B$ is defined on each two adjacent nodes' interactions. In fact, we generally use binary variables (0 or 1) to formulate the objective function, and $\bm{s}_i \in \{ +1, -1 \}$ can be replaced by
\begin{eqnarray}\label{ising_hamiltonian}
&& \bm{x}_i = \frac{\bm{s}_i + 1}{2},
\end{eqnarray}
where $\bm{x}_i \in \{ 0, 1 \}$.

\subsection{Graph Maxcut}

\begin{figure}[ht]
    \centering
    \includegraphics[scale=0.22]{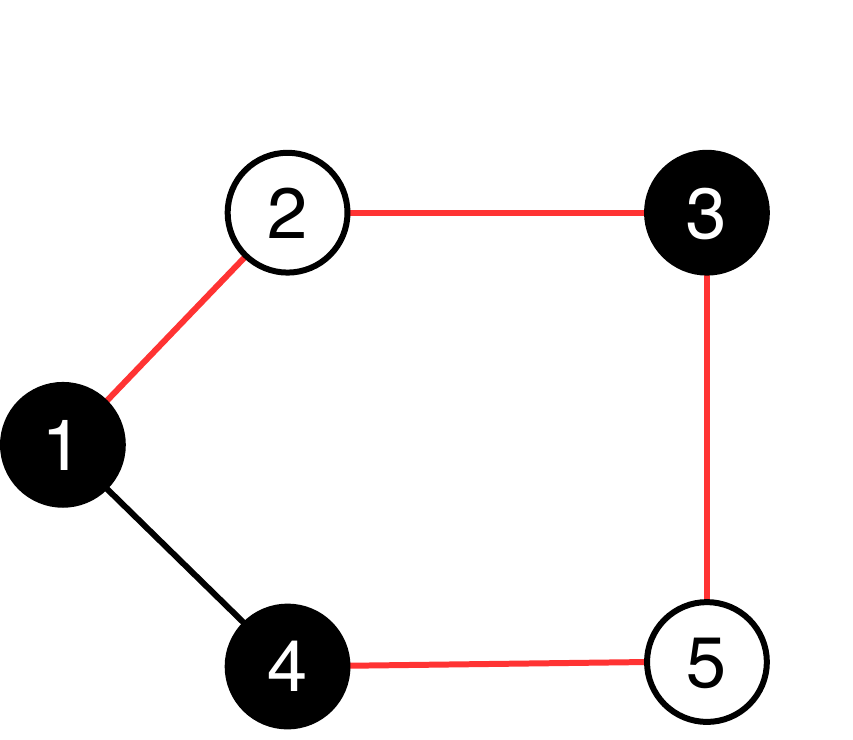}
    \caption{An example of graph maxcut.}
    \label{fig:maxcut}
\end{figure}


The graph maxcut problem is defined as follows. Given a graph $\mathcal{G} = (\mathcal{V}, \mathcal{E}, \bm{W})$, split $\mathcal{V}$ into two subsets $\mathcal{V}^+$ (with edge set $\mathcal{E}^+$) and $\mathcal{V}^-$ (with edge set $\mathcal{E}^-$), and the the cut set is $\delta = \{(i, j) | i \in \mathcal{V}^+, j \in \mathcal{V}^- \}$. The goal is to maximize the cut value: $ \max \sum_{(i, j) \in \delta} \bm{W}_{i, j}$.

\subsubsection{ILP Formulation}
The ILP formulation of graph maxcut is:
\begin{eqnarray}
    &\max& \sum_{(ij)} \bm{W}_{ij} \bm{y}_{ij} \\
    &\text{s.t.}~ &  \bm{y}_{ij} \leq \bm{x}_i + \bm{x}_j, \forall i, j \in \mathcal{V}, i < j, \nonumber  \\
    && \bm{y}_{ij} \leq 2 - \bm{x}_i - \bm{x}_j, \forall i, j \in V, i < j, \nonumber  \\
    && \bm{y}_{ij} \geq \bm{x}_i - \bm{x}_j, \forall i, j \in V, i < j, \nonumber  \\
    && \bm{y}_{ij} \geq - \bm{x}_i + \bm{x}_j, \forall i, j \in V, i < j, \nonumber
\end{eqnarray}
where $\bm{x}_i$ is a binary variable denoting if node $i$ belongs to the selected subset; and $\bm{y}_{ij}$ is 1 if nodes $i$ and $j$ are in different subsets and is 0 otherwise.

\subsubsection{QUBO Formulation}
The QUBO formulation of graph maxcut is:
\begin{equation}\label{graph_maxcut_ising_hamiltonian}
\begin{split}
    \min_{\bm{x}} f(\bm{x}) &= - \frac{1}{2} \sum_{(i, j) \in \mathcal{E}}  \bm{W}_{ij} \left(1 - (2 \bm{x}_i - 1) (2 \bm{x}_j - 1) \right),
\end{split}
\end{equation}
where $\sum_{(i, j) \in \mathcal{E}}  \bm{W}_{i, j}$ is a constant, $\bm{x}_i$ is 1 if node $i \in \mathcal{V}^+$, and 0 otherwise. The cut value $1 - (2 \bm{x}_i - 1) (2 \bm{x}_j - 1)$ is 1 if nodes $i$ and $j$ are in different subsets, and 0 otherwise.

For an illustrative example in the left graph of Fig.~\ref{fig:maxcut}, the edge set is $E = \{(1,2),(1,4)$, $(2,3)$, $(2,4)$, $(3,5) \}$ and the weights are $w_{1,2} = w_{1,4} = w_{2,3} = w_{3,5} = w_{4,5} = 1$. The edge set of black nodes is $\mathcal{E}^+ = \{ (1,4) \}$, and the edge set of white nodes is $\mathcal{E}^- = \emptyset $. The edges connect the two subsets are $\delta = \{(1,2),(2,3), (3,5), (4, 5) \}$. The solution is $\bm{x} \in \{0, 1\}^5$ and the Hamiltonian in (\ref{ising_hamiltonian}) becomes
\begin{eqnarray}
    && \min_{\bm{x}} f(\bm{x}) = \nonumber \\
    &&
    -\left( \frac{1}{2} - \frac{1}{2} (2 \bm{x}_1 - 1) (2 \bm{x}_2 - 1) \right)
    -\left( \frac{1}{2} - \frac{1}{2} (2 \bm{x}_1 - 1) (2 \bm{x}_4 - 1) \right) \nonumber \\
    && -\left( \frac{1}{2} - \frac{1}{2} (2 \bm{x}_2 - 1) (2 \bm{x}_3 - 1) \right)
    -\left( \frac{1}{2} - \frac{1}{2} (2 \bm{x}_2 - 1) (2 \bm{x}_4 - 1) \right) \nonumber \\
    && -\left( \frac{1}{2} - \frac{1}{2} (2 \bm{x}_3 - 1) (2 \bm{x}_5 - 1) \right)
    -\left( \frac{1}{2} - \frac{1}{2} (2 \bm{x}_4 - 1) (2 \bm{x}_5 - 1) \right). \nonumber \\
\end{eqnarray}

\subsubsection{Example}

\begin{figure*}[htbp]
    \centering
    \includegraphics[scale=0.74]{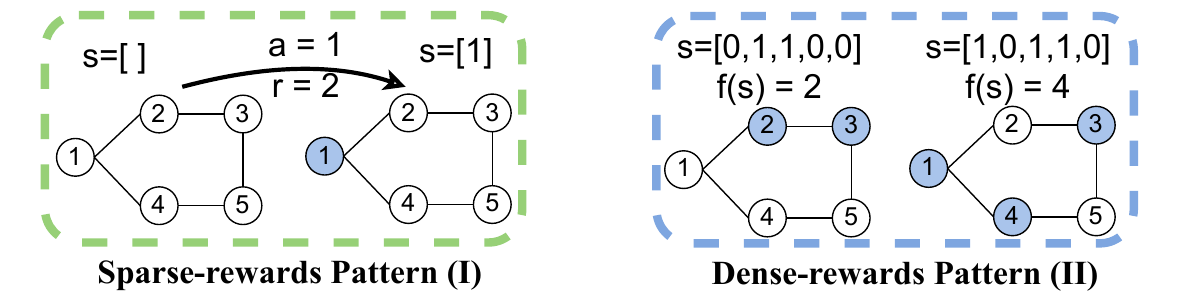}
    \caption{Two patterns for graph maxcut.} 
    \label{fig:parallelSimMaxcut}  
\end{figure*}

\subsubsubsection{\textbf{Sparse-rewards Pattern (I)}} In left part of Fig.~\ref{fig:parallelSimMaxcut}, the initial state is empty, i.e., no node is selected. Then we select node 1 with the maximum Q-value and add it to the state, thus the new state is [1]. The reward is 2.

\subsubsubsection{\textbf{Dense-rewards Pattern (II)}} In right part of Fig.~\ref{fig:parallelSimMaxcut}, the current state is [2, 3], i.e., node 2 and 3 are selected, and the objective value is 2. The new state is [1, 3, 4], i.e., node 1, 3, and 4 are selected, and the objective value is 4.

\subsection{Graph Partitioning}

Given a graph, partition all nodes into two subsets ($\mathcal{V}^+$ and $\mathcal{V}^-$) of equal size $\frac{V}{2}$, such that the number of edges connecting the two subsets is minimized.

\subsubsection{ILP Formulation}
The ILP formulation of graph partitioning is:
\begin{eqnarray}
    &\min& \sum_{(i, j) \in \mathcal{E}} \bm{W}_{ij} \bm{y}_{ij} \\
    &\text{s.t.}~ &  \bm{y}_{i j} \leq \bm{x}_i + \bm{x}_j, \forall i, j \in \mathcal{V}, i < j, \nonumber  \\
    && \bm{y}_{i j} \leq 2 - \bm{x}_i - \bm{x}_j, \forall i, j \in \mathcal{V}, i < j, \nonumber  \\
    && \bm{y}_{i j} \geq \bm{x}_i - \bm{x}_j, \forall i, j \in \mathcal{V}, i < j, \nonumber  \\
    && \bm{y}_{i j} \geq - \bm{x}_i + \bm{x}_j, \forall i, j \in \mathcal{V}, i < j, \nonumber  \\
    && \sum_{i \in \mathcal{V}} \bm{x}_i = \frac{V}{2}, \nonumber
\end{eqnarray}
where $\bm{x}_i$ is a binary variable denoting if node $i$ belongs to the selected subset; and $\bm{y}_{ij}$ is 1 if nodes $i$ and $j$ are in different subsets and is 0 otherwise. The first four constraints calculate the cut value $\bm{y}_{i, j}$ based on $\bm{x}_i$ and $\bm{x}_j$, and the last constraint makes sure that the nodes are partitioned into two subsets with equal size.

\subsubsection{QUBO Formulation}

We consider a node $i \in \mathcal{V}$, and let $\bm{x}_i$ be a binary variable with +1 denoting in the subset $\mathcal{V}^+$ and 0 denoting in the subset $\mathcal{V}^-$. The Hamiltonian is
\begin{eqnarray}
    &&  f_A = \left( \sum_{i \in \mathcal{V}} \bm{x}_i - \frac{V}{2} \right) ^2,  \\
    &&  f_B =  \frac{1}{2} \sum_{(i, j) \in \mathcal{E}} \bm{W}_{ij} \left( 1 - (2 \bm{x}_i - 1) (2 \bm{x}_j - 1) \right).
\end{eqnarray}

\subsubsection{Example}

\begin{figure*}[htbp]
    \centering
    \includegraphics[scale=0.74]{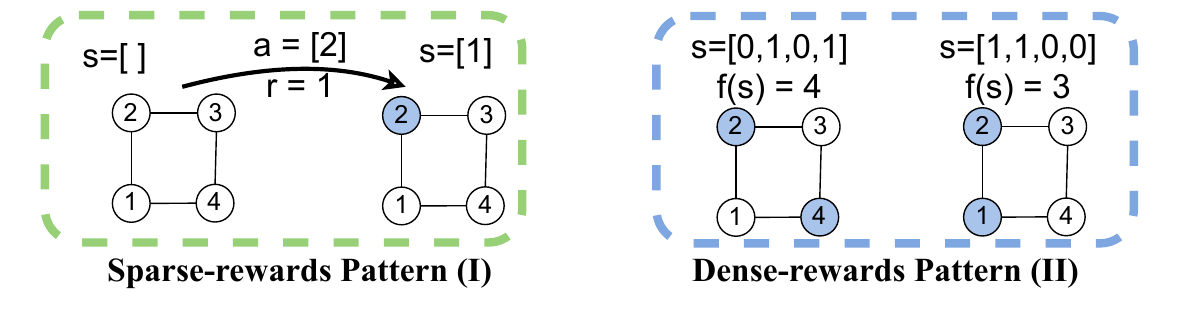}
    \caption{Two patterns for graph partitioning.} 
    \label{fig:parallel_sims_graphpartitioning}  
\end{figure*}

\subsubsubsection{\textbf{Sparse-rewards Pattern (I)}}
In left part of Fig.~\ref{fig:parallel_sims_graphpartitioning}, the initial state is empty, i.e., no node is selected. Then we select node 2 and add it to the state, i.e., the new state is [2]. The reward is 1.

\subsubsubsection{\textbf{Dense-rewards Pattern (II)}}
In right part of Fig.~\ref{fig:parallel_sims_graphpartitioning}, the current state is [2, 4], i.e., node 2 and 4 are put to the set, and the objective value is 4. The new state is [1, 2], i.e., node 1 and 2 are put to the set, and the new objective value is 2.

\subsection{Number Partitioning}

Given a set of $I$ positive numbers $\mathcal{I} = \{ n_1, \ldots, n_I \}$, partition this set of numbers into two disjoint subsets $\mathcal{S}$ and $\mathcal{I} \backslash \mathcal{S}$, such that the discrepancy between the sum of elements in both sets is minimized.

\subsubsection{ILP Formulation}
The ILP formulation of number partitioning is
\begin{eqnarray}
    &\min& y \\
    &\text{s.t.}~ &  \sum_{i \in \mathcal{I}} n_i \bm{x}_i - \sum_{i \in \mathcal{I}} n_i (1 - \bm{x}_i) \geq y, \nonumber \\
    && \sum_{i \in \mathcal{I}} n_i \bm{x}_i - \sum_{i \in \mathcal{I}} n_i (1 - \bm{x}_i) \leq -y, \nonumber \\
    && \bm{x}_i \in \{ 0, 1 \} ~ \forall i \in \mathcal{I}, y \geq 0,
\end{eqnarray}
where $\bm{x}_i$ is a binary variable with 1 denoting the $i$-th element is in the selected subset $\mathcal{S}$, and 0 otherwise, and $y$ is the absolute value of the discrepancy between the sum of elements in both sets.

\subsubsection{QUBO Formulation}
The QUBO formulation of number partitioning is
\begin{eqnarray}
    &\min& f = \left( \sum_{i \in \mathcal{I}} n_i (2 \bm{x}_i - 1) \right) ^2
\end{eqnarray}
where $\bm{x}_i$ is a binary variable with 1 denoting the $i$-th element is in the selected subset $\mathcal{S}$, and 0 otherwise.

\subsubsection{Example}

Let [1, 3, 5, 8, 9] be a list of numbers.

\subsubsubsection{\textbf{Sparse-rewards Pattern (I)}} The initial state is empty, i.e., no number is selected. Then we select number 5 and add it to the state, i.e., the new state is [5]. The reward is 16.

\subsubsubsection{\textbf{Dense-rewards Pattern (II) }} The current state is  [0, 0, 1, 0, 1], i.e., number 5 and 9 are in a set, and others are put into another set. The new state is [0, 0, 1, 1, 0], i.e., remove number 9 and add number 8 to the set. The reward is 4.

\subsection{BILP}
The binary integer linear programming (BILP) aims to obtain the max value an objective function with equation constraints, where all variables are binary. We assume there are $I$ binary variables with indices $\mathcal{I} = \{ 1, \ldots, I \}$ and $J$ constraints with indices $\mathcal{J} = \{ 1, \ldots, J \}$.

\subsubsection{ILP Formulation}
The ILP formulation of BILP is
\begin{eqnarray}
    &\max& \sum_{i \in \mathcal{I}} \bm{c}_i \bm{x}_i \\
    &\text{s.t.}~ &  \sum_{i \in \mathcal{I}} \bm{s}_{j, i} \bm{x}_i = \bm{b}_j, \forall j \in \mathcal{J}, \nonumber
\end{eqnarray}
where $\bm{x}_i$ is a binary variable (1 or 0), $\bm{c}_i$ is a coefficient, and $\bm{b}_j$ is a right-hand constant.

\subsubsection{QUBO Formulation}
The QUBO formulation of BILP is
\begin{eqnarray}
    && \min f = - \sum_{i \in \mathcal{I}} \bm{c}_i \bm{x}_i + \alpha \sum_{j \in \mathcal{J}} \left( \bm{b}_j - \sum_{i \in \mathcal{I}} s_{j, i} \bm{x}_i \right) ^2,
\end{eqnarray}
where $\alpha \gg 1$ is a positive constant.

\subsubsection{Example}

Take a BILP as an example:
\begin{equation} \label{eqn:bilp}
\begin{split}
    \max~ & 3 \bm{x}_1 + 2 \bm{x}_2 \\
    \text{s.t.}~ & 2 \bm{x}_1 + 3 \bm{x}_2 \leq 4, \\
    & \bm{x}_1, \bm{x}_2 \in \{ 0, 1 \}.
\end{split}
\end{equation}

\subsubsubsection{\textbf{Sparse-rewards Pattern (I)}} The initial state is empty, i.e., $\bm{x}_1 = \bm{x}_2 =  0$. Then we select $\bm{x}_1$ and add it to the state, i.e., the new state is [1]. The reward is 3.

\subsubsubsection{\textbf{Dense-rewards Pattern (II) }} The current state is [0, 0], i.e., $ \bm{x}_1 = \bm{x}_2 =  0 $, and the objective value is 0. The new state is [0, 1], i.e., $ \bm{x}_1 = 0, \bm{x}_2 =  1 $, and the objective value is 2.

\subsection{Portfolio Optimization}
We consider $n$ assets $\bm{S}_1, \ldots, \bm{S}_n$ with future returns $\bm{r} = [\bm{r}_1, \ldots, \bm{r}_n]$. The portfolio is denoted by $\bm{x} = [\bm{x}_1, \ldots, \bm{x}_n]$. To ensure the number of assets to hold is $k$, we introduce a binary vector $\bm{y} = [\bm{y}_1, \ldots, \bm{y}_n]$. The symmetric covariance matrix of the returns of assets is denoted by $\bm{A}$. The aim is to minimize the variance with ensuring the total return.

\subsubsection{Quadratic Programming Formulation}
The quadratic programming (QP) formulation of portfolio optimization is
\begin{eqnarray}
    &\min&  \bm{x}^T \bm{A} \bm{x} \\
    &\text{s.t.}~ &  \bm{r}^T \bm{x} \geq R_{\min}, \nonumber \\
    && \bm{1}^T \bm{x} = 1, \nonumber \\
    && \bm{x} \leq B \bm{y}, \nonumber \\
    && \bm{1}^T \bm{y} = k,  \nonumber \\
    && \bm{x} \geq 0, \bm{y} \in \{0, 1\}, \nonumber
\end{eqnarray}
where the superscript $T$ denotes the transpose of a vector or matrix, $R_{\min}$ is the minimum return of all assets, $\bm{1}$ is a column of with all elements being 1, and $B$ is a large positive number.

\subsubsection{QUBO Formulation}
The QUBO formulation of portfolio optimization is
\begin{eqnarray}
    &\min&  \bm{x}^T \bm{A} \bm{x} - \alpha \; \text{sgn} (\bm{r}^T \bm{x} - R_{\min}) + \alpha \; (\bm{1}^T \bm{x} - 1) ^2 \nonumber \\
    && + \alpha \; \text{sgn} (\bm{x} - B \bm{y}) ^2 + \alpha \; (\bm{1}^T \bm{y} - k) ^2, \nonumber \\
\end{eqnarray}
where $\text{sgn}(z)$ is a sign function with 1 if $z >= 0$ and 0 otherwise, and $\alpha$ is a large positive constant to ensure the constraints are satisfied.

\subsubsection{Example}

Take the following as an example:
\begin{eqnarray}
    &\min&  2 \bm{x}^2_1 + \bm{x}^2_2 \\
    &\text{s.t.}~ &  \bm{x}_1 + \bm{x}_2 \geq 0, \nonumber \\
    && \bm{x}_1 + \bm{x}_2 = 1, \nonumber \\
    && \bm{x}_1 \leq B \bm{y}_1, \nonumber \\
    && \bm{x}_2 \leq B \bm{y}_2, \nonumber \\
    && \bm{y}_1 + \bm{y}_2 = 1,  \nonumber \\
    && \bm{x}_1, \bm{x}_2 \geq 0, \bm{y}_1, \bm{y}_2 \in \{0, 1\}, \nonumber
\end{eqnarray}
where $B$ is a large positive value.

\subsubsubsection{\textbf{Sparse-rewards Pattern (I)}} The initial state is empty, i.e., $\bm{x}_1 = \bm{x}_2 =  0$, and then we select $\bm{x}_1$ and add it to the state, i.e., the new state is [1]. The reward is $B - 2$ since the constraint is satisfied now.

\subsubsubsection{\textbf{Dense-rewards Pattern (II) }} The current state is [0, 1], and the objective value is 1. The new state is  [1, 0], and the objective value is 2.

\subsection{MIS}
An independent set $\mathcal{S} \subset \mathcal{V}$ is a set of mutually non-adjacent nodes of the graph. The maximum independent set (MIS) problem aims to obtain the largest independent set.
\subsubsection{ILP Formulation}
The ILP formulation of MIS is
\begin{eqnarray}
    &\max& \sum_{i \in V} \bm{x}_i \\
    &\text{s.t.}~ &  \bm{x}_i + \bm{x}_j \leq 1, \forall (i, j) \in \mathcal{E}, \nonumber
\end{eqnarray}
where $\bm{x}_i$ is a binary variable with 1 denoting in the independent set, and 0 otherwise.

\subsubsection{QUBO Formulation}
If we write the QUBO formulation of MIS as
\begin{eqnarray}
    && \min H =  -\sum_{i \in V} \bm{x}_i - \alpha \sum_{(i, j) \in \mathcal{E}}(2 - \bm{x}_i - \bm{x}_j) ^2,
\end{eqnarray}
where $\alpha \gg 1$ is a constant. However, it does not work since the penalties are different when $\bm{x}_i + \bm{x}_j = 0$ and $\bm{x}_i + \bm{x}_j = 1$. To make the penalties equal under the two cases, we have to introduce the item $\gamma \alpha (1 - \bm{x}_i - \bm{x}_j) ^2$ where $\gamma$ is unknown and should be calculated. We list the values of all cases of $(\bm{x}_i, \bm{x}_j)$:
\begin{table}[t]
    \footnotesize
    \scriptsize
    \centering
    \caption{All cases of $(\bm{x}_i, \bm{x}_j)$ in MIS.}
    \begin{tabular}{|c|c|c|c|}
        \hline
        $\bm{x}_i$ & $\bm{x}_j$ & $- \alpha (2 - \bm{x}_i - \bm{x}_j) ^2$ &  $\gamma \alpha(1 - \bm{x}_i - \bm{x}_j) ^2$   \\
        \hline
        0 & 0 & $-4 \alpha$ & $\gamma \alpha$  \\
        0 & 1 & $-\alpha$ & 0 \\
        1 & 0 & $-\alpha$ & 0 \\
        1 & 1 & 0 & $\gamma \alpha$ \\
        \hline
    \end{tabular}
    \label{tab:all_cases_MIS}
\end{table}
Let $ \alpha (\gamma - 3) = 0$, and we obtain $\gamma = 3$. Therefore, the correct QUBO formulation of MIS is
\begin{eqnarray}
    && \min -\sum_{i \in \mathcal{V}} \bm{x}_i - \alpha \sum_{(i, j) \in \mathcal{E}}(2 - \bm{x}_i - \bm{x}_j) ^2 \nonumber \\
    && \qquad + 3 \alpha \sum_{(i, j) \in \mathcal{E}}(1 - \bm{x}_i - \bm{x}_j) ^2, \nonumber \\
\end{eqnarray}

\subsubsection{Example}

\begin{figure*}[htbp]
    \centering
    \includegraphics[scale=0.74]{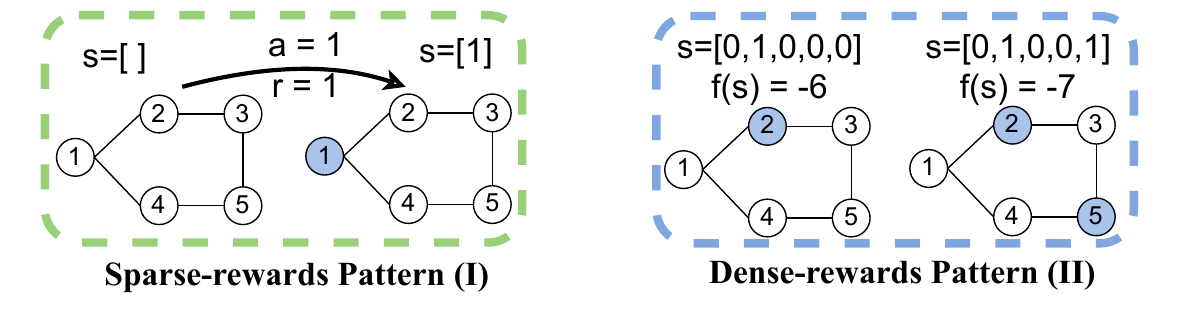}
    \caption{Two patterns for MIS.} 
    \label{fig:parallelSimMIS}  
\end{figure*}

\subsubsubsection{\textbf{Sparse-rewards Pattern (I)}} In left part of Fig.~\ref{fig:parallelSimMIS}, the initial state is empty, i.e., no node is selected. Then we select node 1 with the maximum Q-value and add it to the state, i.e., the new state is [1]. The reward is 1.

\subsubsubsection{\textbf{Dense-rewards Pattern (II) }} In right part of Fig.~\ref{fig:parallelSimMIS}, the current state is [0, 1, 0, 0, 0], which only includes node 2, and the objective value is -6. The new state is [0, 1, 0, 0, 1], which includes node 2 and 5, and the objective value is -7.

\subsection{Knapsack}

\textbf{Knapsack problem}. Given a set of items $\mathcal{I}$, each item $i$ with an integer weight $\bm{W}_i$ and a value $\mu_i$, determine which items to include in the collection so that the total weight is less than or equal to a given limit $U$ and the total value is maximized.

\subsubsection{ILP Formulation}
The ILP formulation of Knapsack is
\begin{eqnarray}
    &\max& \sum_{i \in \mathcal{I}} \mu_i \bm{x}_i \\
    &\text{s.t.}~ &  \sum_{i \in \mathcal{I}} \bm{W}_i \bm{x}_i \leq U, \nonumber
\end{eqnarray}
where $\bm{x}_i$ is a binary variable (1 denoting in the knapsack, and 0 otherwise), and $U$ is a constant.

\subsubsection{QUBO Formulation}

We consider an item $i$, and let $\bm{x}_i$ be a binary variable with 1 denoting in the knapsack and 0 otherwise. Let $\bm{y}_n$ for $1 \leq n \leq U$ be a binary variable with 1 denoting the final weight of the knapsack is $n$ and $0$ otherwise. The QUBO formulation of Knapsack is
\begin{eqnarray}
    && \min_x f = \left( \sum^U_{n = 1} \bm{y}_n \right) ^2 +  \left( \sum^U_{n = 1} n \bm{y}_n - \sum_{i \in \mathcal{I}} \bm{W}_i \bm{x}_i \right) ^2 \nonumber \\
    && \qquad - \alpha \sum_{i \in \mathcal{I}} \mu_i \bm{x}_i,  \nonumber \\
\end{eqnarray}
where $\alpha > 0$ is a weight. The first two items should not be violated; therefore, we require that $0 < \alpha \max(\mu_i) < 1$.

\subsubsection{Example}

We assume there are 3 items, and their values are [1, 1, 2], and their weights are [1, 1, 1], and the limit of total weight is 2.

\subsubsubsection{\textbf{Sparse-rewards Pattern (I)}} The initial state is empty. Then we select item 2 and add it to the state, i.e., the new state is [2]. The reward is 1.

\subsubsubsection{\textbf{Dense-rewards Pattern (II) }} The current state is [0, 1, 0], and the objective value is 1. The new state is  [0, 1, 1], and the objective value is 3.

\subsection{Set Cover}
\textbf{Set cover problem}: Given a finite set $\mathcal{U}$ and subsets $\mathcal{V}_i \subseteq \mathcal{U}$ ($i \in \mathcal{I} = \{ 1, \ldots, I \}$), find the smallest number of subsets so that the union of them is $\mathcal{U}$, i.e., $\bigcup_{i \in \mathcal{I}} \mathcal{V}_i = \mathcal{U}$.

\subsubsection{ILP Formulation}

The ILP formulation of set cover problem is
\begin{eqnarray}
    &\min& \sum_{i \in \mathcal{I}} \bm{x}_i \\
    &\text{s.t.}~ &  \sum_{i: u \in \mathcal{V}_i} \bm{x}_i \geq 1, \forall u \in \mathcal{U}, \nonumber
\end{eqnarray}
where $\bm{x}_i$ is a binary variable with 1 denoting the subset $\mathcal{S}_i$ is selected, and 0 otherwise.

\subsubsection{QUBO Formulation}
Let $\bm{y}_{u, m}$ be a binary variable with 1 denoting the number of subsets which include element $u$ is $m \geq 1$, and 0 otherwise. Let
$\bm{x}_i$ be a binary variable with 1 denoting the subset $\mathcal{V}_i$ is selected, and 0 otherwise. The QUBO formulation of set cover is
\begin{eqnarray}
    \hspace{-0.3in}
    && \min_x H = \sum_{i \in \mathcal{I}} \bm{x}_i + \alpha \sum_{u \in \mathcal{U}} \left( 1 - \sum_{m \in \mathcal{I}} \bm{y}_{u, m} \right) ^2 \nonumber \\
    && \qquad + \alpha \sum_{u \in \mathcal{U}}   \left( \sum_{m \in \mathcal{I}} m \bm{y}_{u, m} - \sum_{i: u \in \mathcal{V}_i} \bm{x}_i \right) ^2,  \nonumber
    \label{eqn:set_cover_QUBO}
\end{eqnarray}
where $\alpha > 1$ is a constant. The first item minimizes the total number of selected subsets; the second item means that exactly one $\bm{y}_{u, m}$ over $m$ must be 1 since each element of $\mathcal{U}$ must be selected a fixed number of times; the third item ensures that the number of times $u$ is included is equal to the number of $\mathcal{V}_i$ which is included.

\subsubsection{Example}

We assume the universe set $U = \{1, 2, 3, 4, 5\}$ and the collection of sets $S = \{ \{1, 2, 3\}, \{2, 4\}, \{4, 5\} \}$.

\subsubsubsection{\textbf{Sparse-rewards Pattern (I)}} The current state is $[4, 5]$. Then we select the first set $\{1, 2, 3\}$ and add it to the state, i.e., the new state is $[1, 2, 3, 4, 5]$. The reward is $B - 2$ since they cover all elements of the universe set.

\subsubsubsection{\textbf{Dense-rewards Pattern (II) }} We assume $\alpha = 10$ in \eqref{eqn:set_cover_QUBO}. The current state is [0, 1, 0], the objective value is 11 since it cannot cover all the elements. The new state is  [1, 0, 1], and the objective value is 2 since they cover all the elements.

\subsection{Graph Coloring}

Given a graph and $I$ colors where each color $i$ with a weight $\bm{W}_i$, color each vertex with a specific color using the minimum sum of weights, such that no edge connects two vertices with the same color.

\subsubsection{ILP Formulation}
The ILP formulation of graph coloring problem is
\begin{eqnarray}
    &\min& \sum_{i \in \mathcal{I}} \bm{W}_i \sum_{v \in \mathcal{V}} \bm{x}_{vi} \\
    &\text{s.t.}~ &  \sum_{i \in \mathcal{I}} \bm{x}_{v i} = 1, \forall v \in \mathcal{V}, \nonumber \\
    && \bm{x}_{ui} + \bm{x}_{vi} \leq 1, \forall (u, v) \in \mathcal{E}, \nonumber
\end{eqnarray}
where $\bm{x}_{vi}$ is a binary variable with 1 denoting vertex $v$ is colored using the $i$-th color, and 0 otherwise.

\subsubsection{QUBO Formulation}
The QUBO formulation of graph coloring problem is
\begin{eqnarray}
    \hspace{-0.6in}
    && \min_x f = \sum_{i \in \mathcal{I}} \bm{W}_i \sum_{v \in \mathcal{V}} \bm{x}_{vi} + B \sum_{v \in \mathcal{V}} \left( 1 - \sum_{i \in \mathcal{I}} \bm{x}_{vi} \right) ^2 \nonumber \\
    && \qquad + B \sum_{(u, v) \in \mathcal{E}} \sum_{i \in \mathcal{I}} \bm{x}_{ui} \bm{x}_{vi}, \nonumber \\
\end{eqnarray}
where $B \gg \bm{W}_i$ is a positive constant, and $\bm{x}_{v, i}$ is a binary variable with 1 denoting vertex $v$ is colored using the $i$-th color, and 0 otherwise.

\subsubsection{Example}

\begin{figure*}[htbp]
    \centering
    \includegraphics[scale=0.74]{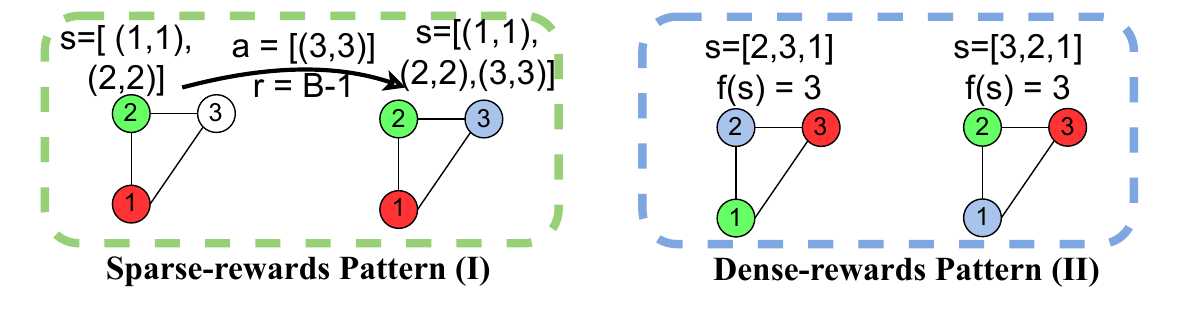}
    \caption{Two patterns for graph coloring.} 
    \label{fig:parallelSimGraphColoring}  
\end{figure*}

We assume color 1, 2, and 3 are denoted by red, green, and blue, respectively.

\subsubsubsection{\textbf{Sparse-rewards Pattern (I)}} In left part of Fig.~\ref{fig:parallelSimGraphColoring}, the current state is [(1,1),(2,2)], i.e., node 1 is colored by color 1 (red), and node 2 is colored by color 2 (green). Then we color node 3 by color 3 (blue) and add it to the state. The new state is [(1,1),(2,2), (3,3)]. The number of used colors increases by 1, thus the reward is $B - 1$.

\subsubsubsection{\textbf{Dense-rewards Pattern (II) }} In right part of Fig.~\ref{fig:parallelSimGraphColoring}, the current state is [2, 3, 1], the objective value is 3. The new state is  [3, 2, 1], and the objective value is still 3 since the number of used colors does not changed.

\subsection{TSP}

\textbf{Traveling salesman problem (TSP)}. Find a tour with the minimum total weights, where the tour is a Hamilton cycle that visits each node of the graph exactly once.

\subsubsection{ILP Formulation}

The ILP formulation of TSP problem is
\begin{eqnarray} \label{eqn:tsp}
\min && \sum_{(u, v) \in \mathcal{E}} \bm{W}_{uv} \bm{x}_{uv}, \\
\text{s.t.} && \sum_{v \in \mathcal{V}, (u, v) \in \mathcal{E}} \bm{x}_{u, v} = 1, u \in \mathcal{V}, \nonumber \\
&& \sum_{u \in \mathcal{V}, (u, v) \in \mathcal{E}} \bm{x}_{u v} = 1, v \in \mathcal{V}, \nonumber \\
&& \bm{t}_u + \bm{W}_{uv} \leq \bm{t}_v + B (1 - \bm{x}_{uv}), \forall (u, v) \in \mathcal{E}, \nonumber \\
&& \bm{x} \in \{ 0, 1 \}, \bm{t} \geq 0, \nonumber
\end{eqnarray}
where $\bm{x}_{uv} = 1$ if edge $(u, v)$ is passed and $0$ otherwise, and $\bm{t}_u$ denotes the arrival time at node $u$, and $B$ is a big positive value. The first and second set of constraints ensure each node is visited exactly once, and the third set of constraints is the subtour elimination.

\subsubsection{QUBO Formulation}

\begin{figure}[t]
    \centering
    \includegraphics[scale=0.58]{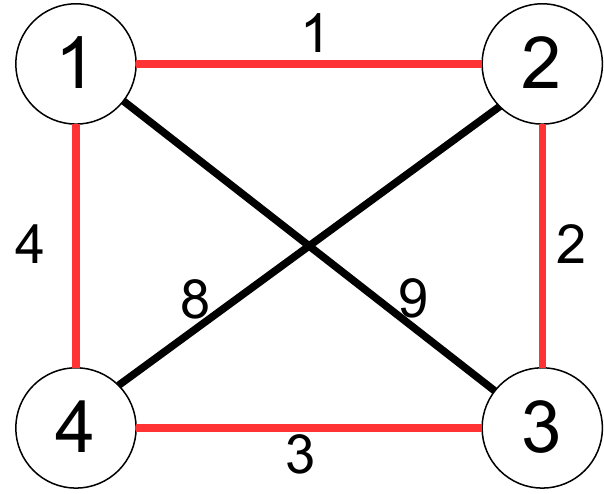}
    \caption{An example of TSP}
    \label{fig:TSP_example}
\end{figure}

\begin{figure}[t]
    \centering
    \includegraphics[scale=0.29]{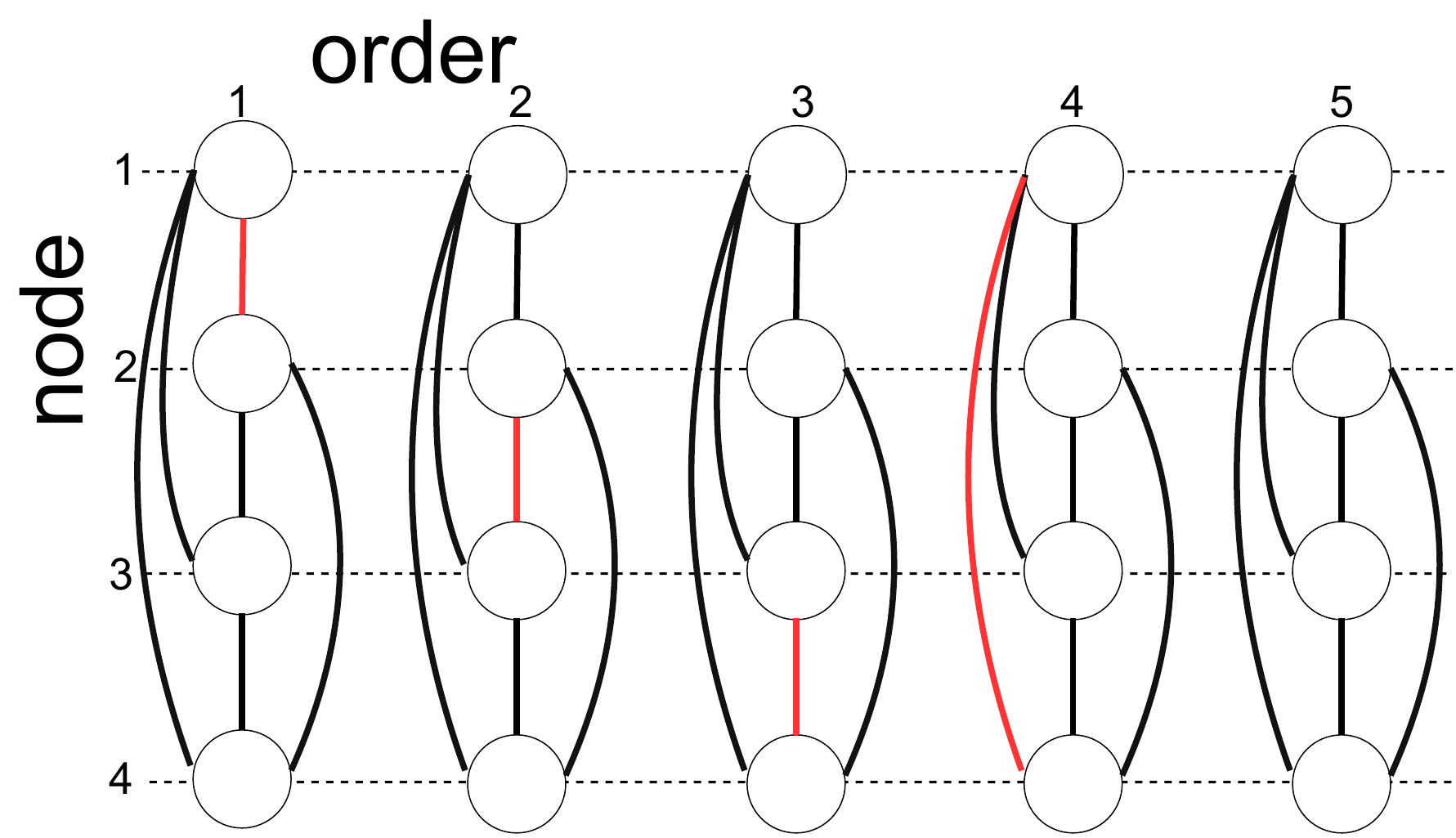}
    \caption{QUBO of TSP.}
    \label{fig:TSP_Ising}
\end{figure}

Let $\bm{x}_{i j}$ be 1 if node $i$ appears with the order $j$ in the cycle and 0 otherwise. The Hamiltonian is
\begin{eqnarray}
    \hspace{-0.3in}
    && \min_{\bm{x}} f_A = \sum^n_{i = 1} \left( 1 - \sum^n_{j = 1} \bm{x}_{ij} \right) ^2 + \sum^n_{j = 1} \left( 1 - \sum^n_{i = 1} \bm{x}_{i j} \right) ^2,  \\
    && \min_{\bm{x}} f_B =  \sum_{(u, v) \notin \mathcal{E}} \sum^n_{j = 1} \bm{x}_{uj} \bm{x}_{vj + 1} + \alpha \sum_{(u, v) \in \mathcal{E}} \bm{W}_{uv} \sum^n_{j = 1} \bm{x}_{u j} \bm{x}_{v j + 1}, \nonumber
\end{eqnarray}
where $\alpha > 0$. $f_A$ ensures that each node appears once in the cycle. For $f_B$, the first item provides a penalty if $(i, j)$ is not the edge, and the second item is the total weights of edges in the cycle.

As shown in Fig.~\ref{fig:TSP_example}, the edge set is $E = \{(1, 2), (1, 3)\ $, $ (1, 4), (2, 3)$, $\ (2, 4), (3, 4)\}$, and the weights $\bm{W}_{1, 2}=\bm{W}_{2, 1}=1$, $\bm{W}_{1, 3} = \bm{W}_{3, 1}=9$, $\bm{W}_{1, 4} = \bm{W}_{4, 1}=4$, $\bm{W}_{2, 3} = \bm{W}_{3, 2}=2$, $\bm{W}_{2, 4} = \bm{W}_{4, 2}=8$, $\bm{W}_{3, 4} = \bm{W}_{4, 3}=3$. The solution at the $k$-th iteration is $\bm{x}^k \in \{-1, +1\}^5$ and its Hamiltonian becomes
\begin{equation}
    \min_{\bm{x}^k} f(\bm{x}^k) = \alpha (\bm{x}^k_{1, 1}\bm{x}^k_{2, 2} + 2 \bm{x}^k_{2, 2}\bm{x}^k_{3, 3} + 3 \bm{x}^k_{3, 3}\bm{x}^k_{4, 4} + 4 \bm{x}^k_{4, 4} \bm{x}^k_{1, 5}) .
\end{equation}

\subsubsection{Example}

\begin{figure*}[htbp]
    \centering
    \includegraphics[scale=0.74]{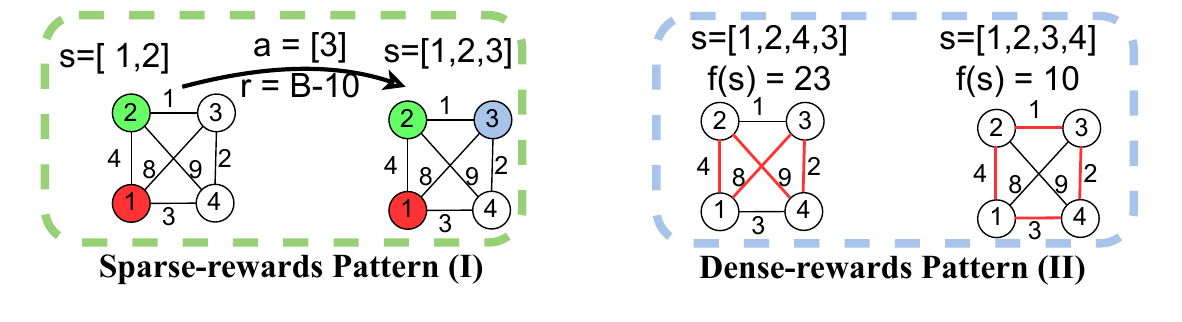}
    \caption{Two patterns for TSP.} 
    \label{fig:parallelSimTSP} 
\end{figure*}

\subsubsubsection{\textbf{Sparse-rewards Pattern (I)}} In left part of Fig.~\ref{fig:parallelSimTSP}, the current state is [1, 2], i.e., edge (1, 2) is passed. Then we select node 3 and add it to the state, i.e., the new state is [1, 2, 3]. Node 4 is clearly the last node. These nodes constitute a Hamiltonian cycle, thus the reward is $B - 10$. The objective value, i.e., the total distance, is 10.

\subsubsubsection{\textbf{Dense-rewards Pattern (II) }} In right part of Fig.~\ref{fig:parallelSimTSP}, the current state is [1,2,4,3], i.e., the path is $1 \Longrightarrow 2 \Longrightarrow 4 \Longrightarrow 3 \Longrightarrow 1$, and the objective value is 23. The new state is [1,2,3,4], i.e., the path is $1 \Longrightarrow 2 \Longrightarrow 3 \Longrightarrow 4 \Longrightarrow 1$, and the objective value is 10.

\subsection{TNCO}

\begin{figure*}[t]
    \centering
    \includegraphics[scale=0.58]{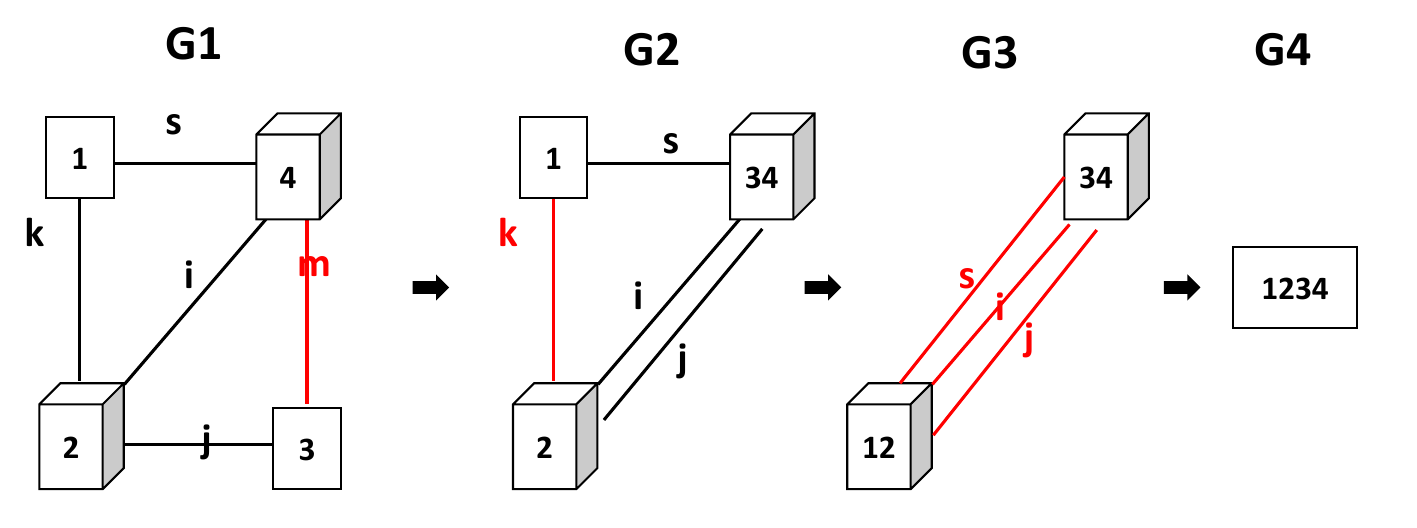}
    \caption{An example of TNCO.}
    \label{fig:tnco_example}
\end{figure*}

Given a graph $\mathcal{G}$ representing a tensor network, where a node represents a tensor, an edge represents a contraction operation, and the weight is the contraction cost defined as the number of multiplications. Starting with $\mathcal{G}_1 = \mathcal{G}$, a contraction ordering path $\bm{P}=\left(\bm{e}_1, \ldots, \bm{e}_{N-1}\right)$ will generate a sequence of graphs $\left(\mathcal{G}_1, \ldots \mathcal{G}_{N-1}, \mathcal{G}_N \right)$, where $\mathcal{G}_t$ with $\mathcal{E}_t$ is the $t$-th tensor network, $\mathcal{G}_N$ has only one tensor, and $\bm{e}_t \in \mathcal{E}_t, t =  1, \ldots, N-1$. The goal is to find a contraction ordering path $P$ with minimum cost.

\subsubsection{ILP Formulation}
The ILP formulation of TNCO is
\begin{equation}
    \begin{split}
        \bm{P}^*(G) &=\argmin\limits_{P}~\sum_{t=1}^{N-1} \bm{W}_t(\bm{e}_t), \\
        \text{s.t.} ~~ \bm{P} &= (\bm{e}_1, \ldots, \bm{e}_{N-1}),  t =  1, ..., N-1,
    \end{split}
\end{equation}
where $\bm{W}_t(\bm{e}_t)$ is defined as the number of multiplications for the tensor contraction along edge $\bm{e}_t$. Fig. \ref{fig:tnco_example} shows a TNCO example with corresponding contacted graphs, where a red solid line denotes a contraction of two nodes. Graph $G_1$ has $V_1=(1,2,3,4), E_1=(k, j, m, i, s), \bm{W}=\{K,J,M,I,S\}$. Assuming that the first contraction operation is on index $m$ in $G_1$, tensors $3$ and $4$ are contracted into tensor $34$ at a computation cost of $IJMS$ multiplications. Then, the graph is updated to $G_2$ with $V_2=(1,2,34), E_2=(k, ij, s), \bm{W}=\{K, IJ, S\}$. Assuming the second contraction operation is on index $k$ in $G_2$, tensor $1$ and $2$ are contracted into tensor $12$ at a computation cost of $SKIJ$ multiplications. The updated graph $G_3$ has $V_3=(12,34), E_3=(sij), \bm{W}=\{sij\}$. Finally, tensors $12$ and $34$ are contracted into a real number using $SIJ$ multiplications.  The total number of multiplications is $IJMS + SKIJ + SIJ$.

\subsubsection{QUBO Formulation}

The QUBO formulation of TNCO problem uses $N(N-1)$ spins $\bm{x}_{u, j}$, where $u$ denotes the tensor and $j$ denotes its order in the TNCO path. We use $\bm{J}^{i}_{u,v}$ to denote the cost introduced by the tensor contraction between $u$ and $v$ for the $i$-th order, $\textit{i.e.}$, the  number of multiplications. The energy of the original TNCO problem has three terms. The first term requires there are exactly two tensors selected at order $j$ along a path. The second term measures the contraction cost at order $j$. These are encoded in the following Hamiltonian:
\begin{equation}
    f(\bm{x}) = \sum_{i=1}^{N-1}\left\{(2-\sum_{u=1}^{N-i}\bm{x}_{u,i})^2 + \sum_{u=1}^{N} \sum_{v=1}^{N} \bm{J}^{i}_{u,v}\bm{x}_{u,i}\bm{x}_{v,i}\right\}.
\end{equation}

\begin{figure}[t]
    \centering
    \includegraphics[scale=0.67]{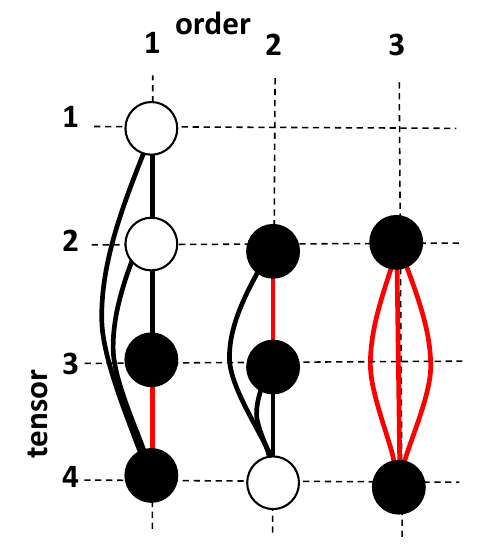}
    \caption{QUBO formulation of TNCO.}
    \label{fig:TNCO_Ising}
\end{figure}

As shown in the right graph in Fig.~\ref{fig:TNCO_Ising}, a red solid line denotes the contraction of two nodes, and the Hamiltonian is
$f(x) = (2-\bm{x}_{1,1}-\bm{x}_{2,1}-\bm{x}_{3,1}-\bm{x}_{4,1})^2
+ (2-\bm{x}_{1,2}-\bm{x}_{2,2}-\bm{x}_{3,2})^2
+ (2-\bm{x}_{1,3}-\bm{x}_{2,3})^2
+ \bm{W}_1(1,4)\bm{x}_{1,1}\bm{x}_{4,1}
+ \bm{W}_1(1,2)\bm{x}_{1,1}\bm{x}_{2,1}
+ \bm{W}_1(2,3)\bm{x}_{2,1}\bm{x}_{3,1}
+ \bm{W}_1(2,4)\bm{x}_{2,1}\bm{x}_{4,1}
+ \bm{W}_1(3,4)\bm{x}_{3,1}\bm{x}_{4,1}
+ \bm{W}_2(1,3)\bm{x}_{1,2}\bm{x}_{3,2}
+ \bm{W}_2(1,2)\bm{x}_{1,2}\bm{x}_{2,2}
+ \bm{W}_2(2,3)\bm{x}_{2,2}\bm{x}_{3,2}
+ \bm{W}_3(1,2)\bm{x}_{1,3}\bm{x}_{2,3}$.

\subsubsection{Example}

\begin{figure*}[htbp]
    \centering
    \includegraphics[scale=0.79]{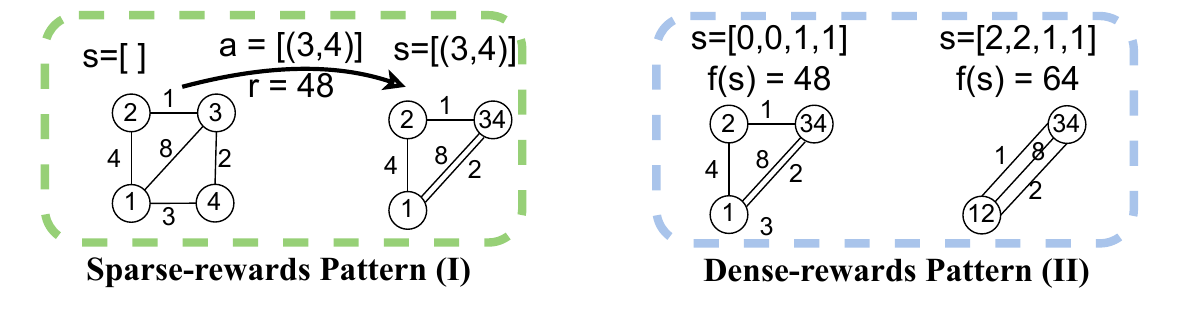}
    \caption{Two patterns for TNCO.} 
    \label{fig:parallelSimTNCO}  
\end{figure*}

\subsubsubsection{\textbf{Sparse-rewards Pattern (I)}} In left part of Fig.~\ref{fig:parallelSimTNCO}, the initial state is empty. Then we select the edge (3, 4) and add it to the state, thus the new state is [(3, 4)]. The reward is 48.

\subsubsubsection{\textbf{Dense-rewards Pattern (II) }} In right right of Fig.~\ref{fig:parallelSimTNCO}, node 3 and node 4 are with the order 1, thus the current state is [0, 0, 1, 1] and the objective value is 48. Then node 1 and node 2 are with the order 2, thus the new state is [2, 2, 1, 1], and the objective value is 64.

\subsection{VRP}

There some goods in a depot denoted by point 0, given a set of $N$ other points $\mathcal{N} = \{ 1, 2, \ldots, N \}$, referred as customers. Each customer $i$ has a demand $q_i \geq 0$. There are a set of vehicles $\mathcal{K} = \{ 1, 2, \ldots, K \}$ with the same capacity $Q > 0$. We define $q_0 = 0$. Design each route for each vehicle so that each vehicle starts from the depot and finally return to the depot after visiting customers, and each customer is visited by exactly one vehicle.

\subsubsection{ILP Formulation}

We introduce binary variables $\bm{x}_{i, j}$ ($(i, j) \in \mathcal{E}$) indicating how often a vehicle directly moves from $i$ to $j$. The ILP formulation of VRP is
\begin{eqnarray} \label{eqn:tsp}
\min && \sum_{(i, j) \in \mathcal{E}} \bm{W}_{ij} \bm{x}_{ij}, \\
\text{s.t.} && \sum_{j \in \delta^+(i)} \bm{x}_{ij} = 1, i \in \mathcal{N}, \nonumber \\
&& \sum_{i \in \delta^-(j)} \bm{x}_{ij} = 1, j \in \mathcal{N}, \nonumber \\
&& \sum_{j \in \delta^+(0)} \bm{x}_{0j} = K,  \nonumber \\
&& \sum_{(i, j) \in \delta^+(S)} \bm{x}_{ij} \geq r(\mathcal{S}), \mathcal{S} \subseteq \mathcal{N}, \mathcal{S} \neq \emptyset, \nonumber \\
&& \bm{x}_{ij} \in \{ 0, 1 \}, \forall (i, j) \in \mathcal{E}, \nonumber
\end{eqnarray}
where $r(\mathcal{S})$ is the minimum number of vehicle routes needed to serve $\mathcal{S}$. The first constraint indicates that each customer has one successor. The second constraint indicates that each customer has one predecessor. The third constraint means that $K$ routes are constructed.  The fourth constraint is serve at the capacity constraints and the subtour elimination constraints.

\subsubsection{QUBO Formulation}

The QUBO formulation of VRP is
\begin{eqnarray}
    \min_x f &=& \sum_{(i, j) \in \mathcal{E}} \bm{W}_{ij} \bm{x}_{ij} +  B \sum_{i \in \mathcal{N}} \left( \sum_{j \in \delta^+(i)} \bm{x}_{ij} - 1 \right) ^2 \nonumber \\
    && +  B \sum_{j \in \mathcal{N}} \left( \sum_{i \in \delta^-(j)} \bm{x}_{ij} - 1 \right) ^2 +  B  \left( \sum_{j \in \delta^+(0)} \bm{x}_{0j} - K \right) ^2 \nonumber \\
    && - B
    \sum_{\mathcal{S} \subseteq \mathcal{N}, \mathcal{S} \neq \emptyset} \text{sgn} \left(\sum_{(i, j) \in \delta^+(S)} \bm{x}_{ij} - r(\mathcal{S}) \right),
\end{eqnarray}
where $\text{sgn}(z)$ is a sign function with 1 if $z >= 0$ and 0 otherwise, and $B$ is a large positive constant to ensure the constraints are satisfied.

\subsubsection{Example}

\begin{figure*}[htbp]
    \centering
    \includegraphics[scale=0.70]{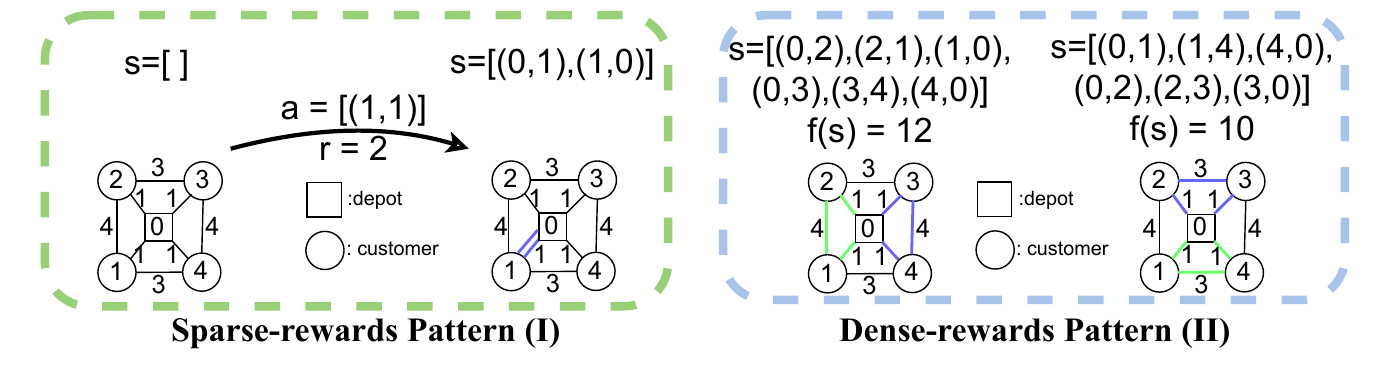}
    \caption{Two patterns for VRP.} 
    \label{fig:parallelSimVRP}  
\end{figure*}
In Fig.~\ref{fig:parallelSimVRP}, the depot is denoted by a square, and a customer is denoted by a circle.

\subsubsubsection{\textbf{Sparse-rewards Pattern (I)}} In left part of Fig.~\ref{fig:parallelSimVRP}, the initial state is empty. Then we select node 1 for vehicle 1, i.e., the action is (1, 1), and add it to the state, and the new state is [(0,1),(1,0)], and the reward is 2.

\subsubsubsection{\textbf{Dense-rewards Pattern (II) }} We assume the path for vehicle 1 is denoted by the green line, and the path for vehicle 2 is denoted by the blue line. In right part of Fig.~\ref{fig:parallelSimVRP}, the current state is [(0,2),(2,1),(1,0), (0,3),(3,4),(4,0)] since the path for vehicle 1 is $0 \Longrightarrow 2 \Longrightarrow 1 \Longrightarrow 0$, and the path for vehicle 2 is $0 \Longrightarrow 3 \Longrightarrow 4 \Longrightarrow 0$, and the objective value is 12. The new state is [(0,1),(1,4),(4,0),(0,2),(2,3),(3,0),] since the path for vehicle 1 is $0 \Longrightarrow 1 \Longrightarrow 4 \Longrightarrow 0$ and the path for vehicle 2 is $0 \Longrightarrow 2 \Longrightarrow 3 \Longrightarrow 0$, and the objective value is 10.

\end{document}